\documentclass[10pt,twocolumn,letterpaper]{article}

\usepackage[pagenumbers]{cvpr} 

\usepackage{url}
\usepackage{amssymb}
\usepackage{amsthm}
\usepackage{booktabs}
\usepackage{cuted}
\usepackage{caption}
\usepackage{enumitem}
\usepackage{graphicx}
\usepackage{multirow}
\usepackage[table]{xcolor}
\numberwithin{equation}{section}

\newtheorem{assumption}{Assumption}
\newtheorem{corollary}{Corollary}

\newtheorem{proposition}{Proposition}

\definecolor{cvprblue}{rgb}{0.21,0.49,0.74}
\usepackage[pagebackref,breaklinks,colorlinks,allcolors=cvprblue]{hyperref}

\def\confName{CVPR}
\def\confYear{2027}

\title{
    RayLift: Beyond Rank-One Lifting for 3D Occupancy Prediction
}

\author{
    Hongjung Lee$^{\star\circ}$ \quad
    Jaewon Lee$^{\star\circ}$ \quad
    Jihong Park$^{\diamond\circ}$ \quad
    Jeongwoo Oh$^{\star\circ}$ \quad
    Songhwai Oh$^{\star\circ}$\\[4pt]
    {\small
    $^{\star}$Seoul National University \quad
    $^{\diamond}$Hanyang University \quad
    $^{\circ}$Sequor Robotics}
}

\begin{document}
\maketitle

\begin{strip}
\centering
\includegraphics[width=\textwidth]{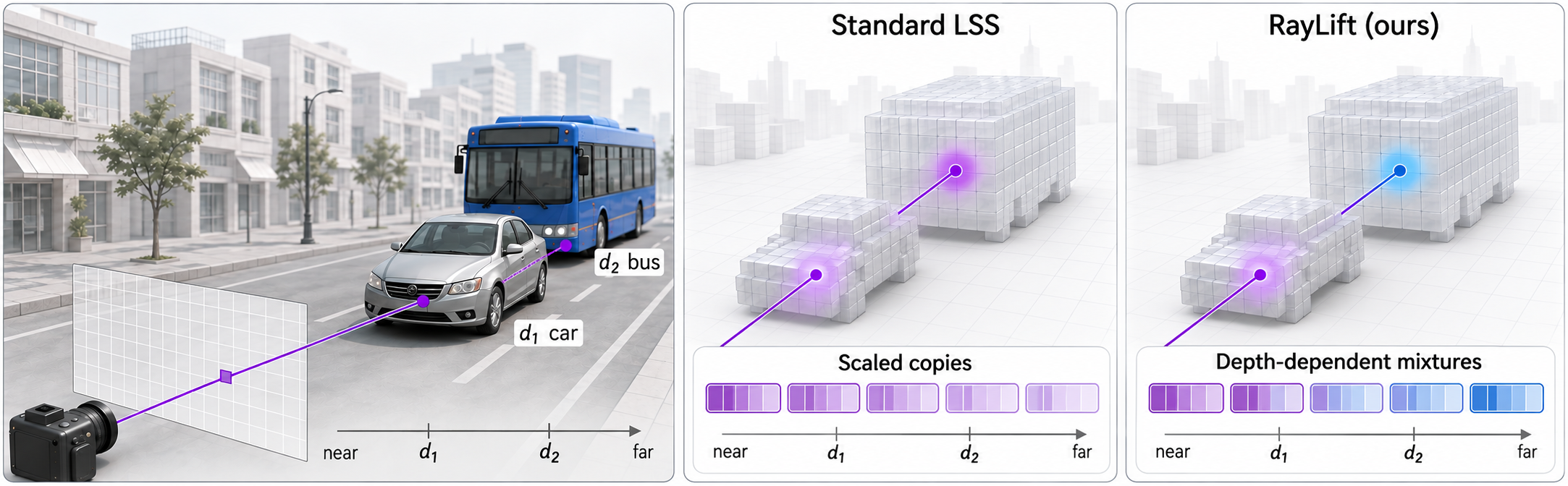}

\captionsetup{hypcap=false}
\captionof{figure}{
\textbf{Beyond rank-one lifting under partial occlusion.}
Standard Lift-Splat-Shoot (LSS) assigns scaled copies of one image feature along each ray, producing a per-ray feature matrix of rank at most one.
RayLift forms depth-dependent mixtures of multiple learned feature heads.
The illustration shows features before voxel aggregation and subsequent 3D reasoning.
}
\label{fig:teaser}
\captionsetup{hypcap=true}
\end{strip}
\begin{abstract}
Camera-based 3D semantic occupancy prediction requires inferring geometry and semantics behind visible surfaces, where foreground and occluded objects may belong to different classes along the same camera ray.
Standard Lift-Splat-Shoot lifts 2D image features into 3D by assigning scalar-weighted copies along each ray, yielding a per-ray representation of rank at most one.
Our analysis shows that, if scalar weighting alone provides insufficient feature separation across depths, the model requires additional variation from surrounding rays to confidently distinguish different semantic classes.
We introduce RayLift, which relaxes the rank-one restriction by learning multiple feature heads per ray and using geometry-conditioned optimal transport routing to form depth-dependent feature mixtures before voxel aggregation.
Near-to-far spatial propagation and visibility-conditioned temporal fusion additionally support occupancy inference in occluded regions.
Experiments on Occ3D-nuScenes, SurroundOcc, and Occ3D-Waymo demonstrate consistent improvements.
Notably, RayLift achieves $45.4\,\mathrm{RayIoU}$ on Occ3D-nuScenes and $36.6\,\mathrm{mIoU}$ on Occ3D-Waymo, exceeding ALOcc by $1.7$ and $6.5$ points, respectively.
\end{abstract}
\section{Introduction}
\label{sec:intro}

Camera-based 3D semantic occupancy prediction estimates scene geometry and semantics on a voxel grid, providing a detailed 3D representation for autonomous driving~\citep{huang2023tpvformer,wei2023surroundocc,tian2024occ3d}.
Occlusion makes this task particularly challenging: a camera directly observes visible surfaces, while the occupancy model must also infer what lies behind them~\citep{li2023voxformer,jiang2024symphonies}.
For example, a car may partially occlude a bus, as illustrated in Fig.~\ref{fig:teaser}.
Along a camera ray intersecting both objects, the model must predict different semantic classes at the foreground and occluded locations, even though both project to the same image pixel.
The lifting operation determines how the image feature associated with that ray contributes at each depth, shaping the input to subsequent 3D reasoning.

Lift-Splat-Shoot (LSS) lifts an image feature map into 3D by assigning scalar depth weights to each feature~\citep{philion2020lift,huang2021bevdet}.
For occupancy prediction, the resulting frustum features are splatted into an ego-centric voxel grid for subsequent 3D processing~\citep{li2023fbbev,ma2024cotr,chen2025alocc}.
Specifically, for an image feature $\mathbf{f}_{u,v}$ at feature-map location $(u,v)$, scalar lifting constructs the feature at depth bin $d$ as $\mathbf{L}_{u,v,d}=w_{u,v,d}\,\mathbf{f}_{u,v}$, where $w_{u,v,d}\geq 0$ is the predicted lifting weight.
These weights determine where and how strongly the image feature contributes, but every depth bin receives a scaled copy of the same vector.
Stacking the lifted features along a camera ray therefore produces a matrix of rank at most one.

We analyze how this \emph{rank-collapse obstruction} affects the model's ability to confidently distinguish different semantic classes along the same ray.
Assuming the shared local backbone is Lipschitz-continuous and followed by a shared linear classifier, we derive a lower bound on the required separation between local feature patches at two depths (Sec.~\ref{sec:theory}).
When variation within the subspace spanned by the shared image feature is insufficient to meet this bound, additional variation must come from surrounding rays.
These conditions motivate both additional feature variation during lifting and explicit propagation of spatial context.

We introduce \textbf{RayLift}, which relaxes the rank-one restriction through \emph{multi-feature lifting with optimal transport routing}.
At each feature-map location, multiple learned transformations produce a set of feature heads from the image feature.
Optimal transport routing~\citep{cuturi2013sinkhorn} forms depth-dependent mixtures of these heads according to image--geometry affinities, with a target depth marginal derived from the predicted lifting masses and a uniform target head marginal.
These mixtures allow visible and occluded locations along the same ray to receive distinct feature combinations prior to voxel aggregation.
Frustum-level semantic supervision further encourages the lifted features to carry class information.

To further support reasoning about occluded regions, we complement multi-feature lifting with spatial and temporal context.
\emph{Causal ray-radial convolution} propagates voxel features from smaller to larger radii on an ego-centric polar grid, providing a near-to-far pathway for incorporating surrounding scene information.
\emph{Visibility-conditioned temporal fusion} additionally augments voxel features with predicted visibility, allowing the model to account for occlusion when reusing observations from previous frames.

We evaluate RayLift on Occ3D-nuScenes~\citep{caesar2020nuscenes,tian2024occ3d}, SurroundOcc~\citep{wei2023surroundocc}, and Occ3D-Waymo~\citep{sun2020waymo,tian2024occ3d}, demonstrating consistent improvements across all three benchmarks.
On Occ3D-nuScenes, RayLift achieves $45.4\,\mathrm{RayIoU}$, exceeding ALOcc~\citep{chen2025alocc} by $1.7$ points overall.
On Occ3D-Waymo, RayLift achieves $36.6\,\mathrm{mIoU}$, exceeding ALOcc by $6.5$ points.
Ablation studies and analysis of the lifted features further examine the contributions of the proposed components and the resulting per-ray representations.

We summarize our contributions as follows:
\begin{itemize}
    \item We derive conditions under which scalar lifting requires feature variation from surrounding rays to confidently predict different semantic classes along the same ray.
    \item We introduce RayLift, centered on multi-feature lifting with geometry-conditioned optimal transport routing and complemented by causal ray-radial convolution and visibility-conditioned temporal fusion.
    \item We demonstrate improved occupancy prediction across three benchmarks, supported by component ablations and analysis of the learned per-ray representations.
\end{itemize}
\section{Related Work}
\label{sec:related}

\paragraph{Camera-based 3D occupancy prediction.}
Camera-based scene completion and occupancy prediction estimate geometry and semantics from monocular or surround-view images~\citep{cao2022monoscene,wei2023surroundocc,tong2023scene}.
Benchmarks such as Occ3D and OpenOccupancy support evaluation of dense surrounding-scene predictions~\citep{tian2024occ3d,wang2023openoccupancy}.
Existing methods explore planar, compact, and factorized feature representations~\citep{huang2023tpvformer,ma2024cotr,zhao2024lowrankocc}, as well as voxel-query, sparse, and hierarchical ones~\citep{wang2024panoocc,liu2024sparseocc,wang2024opus,shi2024osp,lu2024octreeocc}.
Efficiency-oriented designs further combine BEV and voxel processing or separate geometric and semantic computation~\citep{hou2024fastocc,he2025gsdocc}.
Complementary to these advances in scene representation and processing, our work focuses on the feature variation available across depths during camera-to-3D lifting and its implications for subsequent contextual reasoning.

\paragraph{Camera-to-3D lifting.}
Lift-Splat-Shoot (LSS) constructs frustum features using scalar depth weights before aggregation in BEV, forming the basis of many camera-based perception methods~\cite{philion2020lift,huang2021bevdet}.
Subsequent work improves geometric estimation through explicit depth supervision and stereo cues~\cite{li2023bevdepth,li2023bevstereo,miao2023occdepth}, and develops efficient or adaptive view transformations~\citep{zhou2023matrixvt,li2023fbbev,li2023dfa3d}.
For occupancy prediction, ALOcc redistributes lifting mass toward occluded regions and encourages consistency between image and voxel semantics~\citep{chen2025alocc}.
Beyond redistributing lifting mass, RayLift relaxes the per-ray rank-one constraint by forming depth-dependent mixtures of multiple learned feature heads through geometry-conditioned optimal transport.

\paragraph{Occlusion and contextual reasoning.}
Prior work uses spatial aggregation and contextual queries to infer scene structure beyond visible surfaces~\citep{li2023voxformer,jiang2024symphonies,wei2023surroundocc,zhang2023occformer}.
Rendering-based supervision can additionally use rays from neighboring frames to broaden viewpoint coverage~\citep{pan2024renderocc}, while temporal feature fusion incorporates historical observations~\citep{liao2025stcocc}.
To support such contextual reasoning, RayLift complements multi-feature lifting with directed near-to-far propagation on an ego-centric polar grid and temporal fusion conditioned on predicted visibility.
\section{The Rank-Collapse Obstruction}
\label{sec:theory}

We analyze how the rank-one structure of scalar lifting affects the feature separation needed to predict different semantic classes confidently along a camera ray.
We first derive a lower bound on the difference required between local feature patches at two depths (Sec.~\ref{sec:bound}), then show when surrounding rays must supply additional variation (Sec.~\ref{sec:context-burden}).


\paragraph{Preliminaries.}
For a single camera, let $\mathbf{f}_{u,v}\in\mathbb{R}^{C}$ denote the image feature at location $(u,v)$ on an $H_f\times W_f$ feature map.
Lifting over $D$ depth bins constructs a 3D frustum feature tensor $\mathbf{L}\in\mathbb{R}^{H_f\times W_f\times D\times C}$ before voxel aggregation.
Each vector $\mathbf{L}_{u,v,d}\in\mathbb{R}^{C}$ represents the lifted feature at depth bin $d$ along the camera ray corresponding to $(u,v)$.
Under scalar lifting,
\begin{equation}
    \mathbf{L}_{u,v,d}
    = w_{u,v,d}\,\mathbf{f}_{u,v},
    \label{eq:lift}
\end{equation}
where $w_{u,v,d}\geq 0$ is the lifting weight.
Collecting the weights as $\mathbf{w}_{u,v}=[w_{u,v,1},\ldots,w_{u,v,D}]^{\top}$, the slice along a single ray is the matrix
$\mathbf{L}_{u,v,:}=\mathbf{w}_{u,v}\,\mathbf{f}_{u,v}^{\top}\in\mathbb{R}^{D\times C}$,
which has rank at most one.
The weights determine where and how strongly the image feature contributes, but cannot introduce independent feature variation across depth.
Appendix~\ref{app:rank-one} provides the derivation.


\subsection{Feature Separation for Confident Predictions}
\label{sec:bound}


For a fixed camera ray $(u,v)$, let $P_d\in\mathbb{R}^{M\times C}$ denote a flattened local patch of the voxel feature volume obtained by splatting $\mathbf{L}$, centered at the voxel intersected by the ray at depth $d$.
The $M$ spatial positions are arranged into rows using a fixed ordering of voxel offsets relative to the patch center, with feature channels forming the columns.
A shared 3D backbone $\phi$ maps this patch to a voxel feature, and a shared linear classifier assigns the class score
\begin{equation}
    s_{u,v,d,k}=
    \langle\phi(P_d),\mathbf{c}_k\rangle+b_k,
    \label{eq:class-score}
\end{equation}
where $\mathbf{c}_k$ and $b_k$ are the weight vector and bias for class $k$, shared across depths.
We assume that $\phi$ is $L_g$-Lipschitz, with $L_g>0$, so that
\begin{equation}
    \lVert\phi(P)-\phi(Q)\rVert_2\leq L_g
    \,\lVert P-Q\rVert_F
    \label{eq:backbone-lipschitz}
\end{equation}
for input patches $P$ and $Q$ in the domain of the analysis.
Appendix~\ref{app:backbone-scope} specifies the backbone and patch assumptions.


For two semantic classes $a$ and $b$, define the pairwise margin
$m_{a,b}(d):=s_{u,v,d,a}-s_{u,v,d,b}$.
A positive margin favors class $a$ over class $b$, while a negative margin favors class $b$ over class $a$.
Requiring the two depths to favor different classes with pairwise margins of at least $\gamma>0$ yields the following necessary condition.

\begin{proposition}[Necessary feature separation]
\label{prop:divergence}
For any $\gamma>0$ and classes $a,b$ with $\mathbf{c}_a\neq\mathbf{c}_b$, if
\begin{equation}
    m_{a,b}(d_1)\geq\gamma,\qquad
    m_{a,b}(d_2)\leq-\gamma,
\end{equation}
then
\begin{equation}
\begin{aligned}
    \lVert\phi(P_{d_1})-\phi(P_{d_2})\rVert_2
    &\geq
        \frac{2\gamma}
        {\lVert\mathbf{c}_a-\mathbf{c}_b\rVert_2},\\
    \lVert P_{d_1}-P_{d_2}\rVert_F
    &\geq\underbrace{
        \frac{2\gamma}
        {L_g\,\lVert\mathbf{c}_a-\mathbf{c}_b\rVert_2}
    }_{\displaystyle\Delta_{\mathrm{req}}}.
    \label{eq:bound}
\end{aligned}
\end{equation}
\end{proposition}
The proof is provided in Appendix~\ref{app:proof-divergence}.


\paragraph{Interpretation.}
The margin conditions require the pairwise class score to change by at least $2\gamma$ between depths, with the shared classifier biases canceling in this difference.
Because the Lipschitz condition limits how strongly the backbone can amplify differences between input patches, those patches must differ by at least $\Delta_{\mathrm{req}}$.
Although this bound applies independently of the lifting formulation, scalar lifting confines target-ray contributions to $\operatorname{span}\{\mathbf{f}_{u,v}\}$.
Sec.~\ref{sec:context-burden} shows that, if variation within this subspace is insufficient to meet the bound, surrounding rays must supply additional variation.

\subsection{Cross-Ray Context Requirements}
\label{sec:context-burden}

\begin{figure*}[t]

\begin{center}
\includegraphics[width=\linewidth]{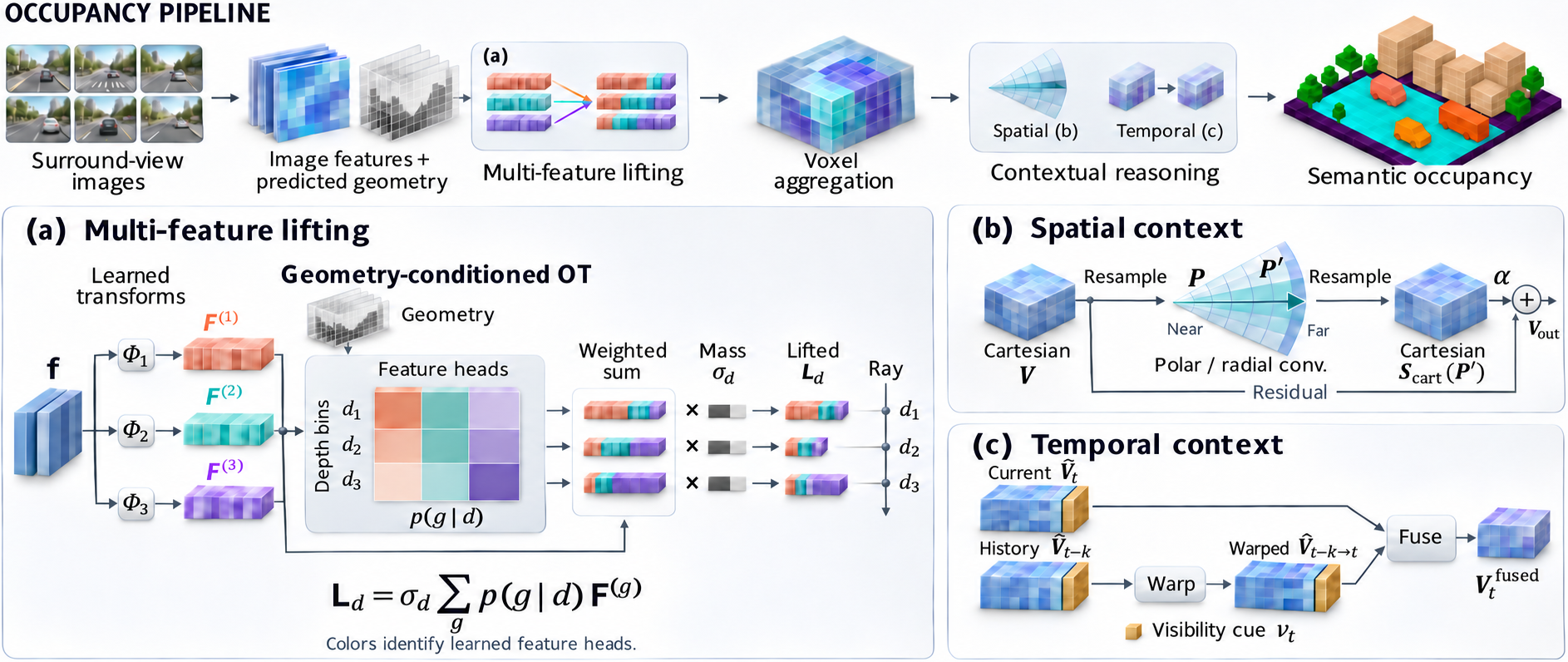}
\end{center}

\caption{
\textbf{Overview of RayLift.}
(a) Geometry-conditioned optimal-transport routing combines multiple feature heads into depth-dependent feature mixtures before splatting.
(b) Causal ray-radial convolution resamples voxel features into polar coordinates and propagates context from smaller to larger radius through a residual branch.
(c) Visibility-conditioned temporal fusion derives a voxel visibility cue from the first-hit distribution and augments historical voxel features with this cue before warping and fusion.
}

\label{fig:method}
\end{figure*}


We now show that insufficient separation within the target ray's feature subspace requires additional variation from surrounding rays to satisfy the margin conditions in Proposition~\ref{prop:divergence}.
For a nonzero image feature $\mathbf{f}_{u,v}$, let $\Pi_{u,v}$ and $\Pi_{u,v}^{\perp}$ denote the orthogonal projections onto $\operatorname{span}\{\mathbf{f}_{u,v}\}$ and its orthogonal complement, respectively:
\begin{equation}
    \Pi_{u,v}:=
        \frac{\mathbf{f}_{u,v}\mathbf{f}_{u,v}^{\top}}
        {\lVert\mathbf{f}_{u,v}\rVert_2^2},
    \qquad
    \Pi_{u,v}^{\perp}:=I-\Pi_{u,v}.
\end{equation}
These projections act on the feature channels of each patch.
The separation between the two patches within the shared feature subspace is
\begin{equation}
    \Delta_{\parallel}:=
    \lVert(P_{d_1}-P_{d_2})\,\Pi_{u,v}\rVert_F.
\end{equation}
This quantity includes variation from both the target ray and surrounding rays projected onto this subspace.


To identify the source of separation outside this subspace, we decompose each patch as
$P_d=P_d^{\mathrm{ray}}+P_d^{\mathrm{off}}$,
where the two terms collect contributions from the target ray and all other rays, respectively.
Under scalar lifting, every target-ray contribution is a scalar multiple of $\mathbf{f}_{u,v}$, so
$P_d^{\mathrm{ray}}\,\Pi_{u,v}^{\perp}=0$.
Together with the orthogonality of the projections and Proposition~\ref{prop:divergence}, this property yields the following result.

\begin{corollary}[Cross-ray separation requirement]
If the margin conditions in Proposition~\ref{prop:divergence} hold, then
\label{cor:context-directions}
\begin{equation}
    \lVert
        (P_{d_1}^{\mathrm{off}}-P_{d_2}^{\mathrm{off}})
        \,\Pi_{u,v}^{\perp}
    \rVert_F\geq
    \sqrt{
        \left[
            \Delta_{\mathrm{req}}^2-
            \Delta_{\parallel}^2
        \right]_+
    },
    \label{eq:context-burden}
\end{equation}
where $[x]_+:=\max(x,0)$.
\end{corollary}
The proof is provided in Appendix~\ref{app:proof-context-burden}.


\paragraph{Implications for RayLift.}
If $\Delta_{\parallel}^2<\Delta_{\mathrm{req}}^2$, separation within the shared feature subspace is insufficient to support the prescribed class margins.
The remaining separation must occur outside this subspace, where scalar lifting supplies no target-ray contribution.
Surrounding rays must therefore supply this additional variation.
These observations motivate both richer feature variation during lifting and explicit propagation of surrounding context.
Multi-feature lifting allows non-collinear features at different depths along a ray, while causal ray-radial convolution provides a near-to-far pathway for incorporating surrounding scene information.


\section{RayLift}
\label{sec:method}

RayLift relaxes the rank-one lifting restriction by constructing depth-dependent mixtures of multiple learned feature heads.
Geometry-conditioned optimal transport assigns the mixture weights, allowing different depths along a camera ray to receive distinct feature combinations before voxel aggregation (Sec.~\ref{sec:mfl}).
We further incorporate spatial and temporal context to infer occupancy in occluded regions.
Causal ray-radial convolution propagates spatial context from smaller to larger ego-centric radii (Sec.~\ref{sec:crrc}), while visibility-conditioned temporal fusion uses predicted visibility to guide feature aggregation across frames (Sec.~\ref{sec:vgf}).
Figure~\ref{fig:method} summarizes the framework.


\subsection{Optimal-Transport-Routed Multi-Feature Lifting}
\label{sec:mfl}

Scalar lifting assigns scaled copies of a single image feature across depths along a camera ray (Sec.~\ref{sec:theory}).
RayLift relaxes this rank-one restriction through multi-feature lifting (MFL), which transforms the image feature $\mathbf{f}_{u,v}\in\mathbb{R}^{C}$ at feature-map location $(u,v)$ into $G$ feature heads:
\begin{equation}
    \mathbf{F}^{(g)}_{u,v}=
    \Phi_g(\mathbf{f}_{u,v})\in\mathbb{R}^{C},
    \qquad g=1,\ldots,G,
\end{equation}
where $\Phi_g$ is a learned feature transformation for head $g$.
For each depth bin $d$, a conditional routing distribution $p_{u,v}(g\mid d)$ specifies the relative weight of feature head $g$.
Let $\boldsymbol{\sigma}_{u,v}\in\mathbb{R}^{D}_{+}$ denote the lifting masses predicted by the geometry branch over the $D$ depth bins.
The routed feature is
\begin{equation}
    \mathbf{L}_{u,v,d}=
    \sigma_{u,v,d}\sum_{g=1}^{G}
    p_{u,v}(g\mid d)\,\mathbf{F}^{(g)}_{u,v}.
    \label{eq:routed-lift}
\end{equation}
Here, $\sigma_{u,v,d}$ controls how strongly depth bin $d$ contributes, while $p_{u,v}(g\mid d)$ determines its feature composition.
Depth-dependent routing therefore allows locations along the same ray to receive different feature combinations even at depths with equal lifting masses.


\paragraph{Geometry-conditioned optimal transport.}
To condition routing on image content and predicted geometry, we construct head--depth affinities $\mathbf{A}_{u,v}\in\mathbb{R}^{G\times D}$ from image-conditioned head queries and geometry-conditioned depth keys.
Each entry $A_{u,v,g,d}$ measures the compatibility between feature head $g$ and depth bin $d$.
Independent normalization at each depth leaves total head usage across the ray unconstrained.
We therefore formulate routing jointly as entropy-regularized optimal transport~\citep{cuturi2013sinkhorn} with prescribed head and depth marginals.
The ideal transport plan $\boldsymbol{\Gamma}_{u,v}\in\mathbb{R}^{G\times D}_{+}$ assigns mass $\Gamma_{u,v,g,d}$ from depth bin $d$ to head $g$ and solves
\begin{equation}
\begin{aligned}
    \boldsymbol{\Gamma}_{u,v}
    &=\arg\max_{\boldsymbol{\Gamma}\geq0}
    \,\langle\boldsymbol{\Gamma},\mathbf{A}_{u,v}\rangle
    +\tau H(\boldsymbol{\Gamma})\\
    &\mathrm{s.t.}\quad
    \boldsymbol{\Gamma}\mathbf{1}_{D}
    =\boldsymbol{\mu},\quad
    \boldsymbol{\Gamma}^{\top}\mathbf{1}_{G}
    =\boldsymbol{\nu}_{u,v}.
    \label{eq:ot}
\end{aligned}
\end{equation}
Here, $H$ denotes transport entropy and $\tau>0$ controls its strength.
The head marginal $\boldsymbol{\mu}$ is uniform with $\mu_g=1/G$, while the depth marginal $\boldsymbol{\nu}_{u,v}$ is obtained by normalizing the predicted lifting masses $\boldsymbol{\sigma}_{u,v}$.
The all-ones vectors $\mathbf{1}_D$ and $\mathbf{1}_G$ sum over depths and heads, respectively.
These constraints balance total routed mass across heads while allowing the feature mixtures to vary with depth.

For an exact transport plan and depth bins with $\nu_{u,v,d}>0$, the conditional routing distribution is
\begin{equation}
    p_{u,v}(g\mid d)=
    \frac{\Gamma_{u,v,g,d}}{\nu_{u,v,d}}.
    \label{eq:conditional-routing}
\end{equation}
In practice, we approximate Eq.~\ref{eq:ot} using five log-domain Sinkhorn iterations and normalize each depth column by its computed mass to obtain the routing weights used in Eq.~\ref{eq:routed-lift}.
Affinity construction, numerical stabilization, and solver details are provided in Appendix~\ref{app:mfl-details}.


\paragraph{Per-ray rank capacity.}
Let $\mathbf{R}_{u,v}\in\mathbb{R}^{D\times G}$ contain the routing weights, with
$[\mathbf{R}_{u,v}]_{d,g}=p_{u,v}(g\mid d)$.
Let $\mathbf{H}_{u,v}\in\mathbb{R}^{G\times C}$ stack the feature heads as rows, with
$[\mathbf{H}_{u,v}]_{g,:}=(\mathbf{F}^{(g)}_{u,v})^\top$.
The per-ray lifted representation can then be written as
\begin{equation}
    \mathbf{L}_{u,v,:}=
    \operatorname{diag}(\boldsymbol{\sigma}_{u,v})
    \,\mathbf{R}_{u,v}\,\mathbf{H}_{u,v},
    \qquad
    \operatorname{rank}(\mathbf{L}_{u,v,:})\leq G.
    \label{eq:mfl-rank}
\end{equation}
MFL therefore permits higher-rank representations along each ray.
Setting $G=1$ restores the rank-one restriction.


\paragraph{Frustum-level supervision.}
The increased rank capacity alone does not guarantee meaningful depth-wise specialization.
We therefore supervise semantic predictions from the routed frustum features before splatting, using the same mask and dice objectives as the occupancy head:
\begin{equation}
    \mathcal{L}_{\mathrm{frust}}=
    \mathcal{L}_{\mathrm{mask}}^{\mathrm{frust}}+
    \mathcal{L}_{\mathrm{dice}}^{\mathrm{frust}}.
    \label{eq:frustum-loss}
\end{equation}
Depth-specific target construction, sampling, and loss weighting are detailed in Appendix~\ref{app:training-details}.

\subsection{Causal Ray-Radial Convolution}
\label{sec:crrc}

We complement multi-feature lifting with causal ray-radial convolution (CRRC) to propagate spatial context from near to far.
This ordering is motivated by occlusion along camera rays, where nearer surfaces can obscure farther regions.


\paragraph{Causal radial aggregation.}
After multi-camera splatting, we use ego-centric radius as a common proxy for viewing depth in the ground plane and implement near-to-far propagation on a polar grid.
Given an ego-centric voxel feature volume
$\mathbf{V}\in\mathbb{R}^{C\times X\times Y\times Z}$,
where $C$ is the feature dimension and $X$, $Y$, and $Z$ are the Cartesian grid dimensions,
we resample it into a polar representation
$\mathbf{P}\in\mathbb{R}^{C\times N_R\times N_\theta\times Z}$,
where $N_R$ and $N_\theta$ are the numbers of radial and azimuthal bins.
At each azimuth and height, we apply a causal convolution along radius:
\begin{equation}
    \mathbf{P}'_{:,r,\theta,z}=
    \psi\left(
        \sum_{k=0}^{K-1}
        \mathbf{W}_k\,\mathbf{P}_{:,r-k\delta,\theta,z}
    \right),
    \label{eq:causal-conv}
\end{equation}
where $r$, $\theta$, and $z$ index radius, azimuth, and height,
$K$ is the radial kernel size,
$\delta$ is the dilation,
$\mathbf{W}_k\in\mathbb{R}^{C\times C}$ are learnable channel-mixing weights,
and $\psi$ denotes normalization followed by activation.
The radial kernel aggregates features only from the current radius and smaller radii, establishing a near-to-far propagation pathway.


We then resample the processed features back to the Cartesian grid and add them residually:
\begin{equation}
    \mathbf{V}_{\mathrm{out}}=
    \mathbf{V}+\alpha\,\mathcal{S}_{\mathrm{cart}}(\mathbf{P}'),
    \label{eq:rezero}
\end{equation}
where $\mathcal{S}_{\mathrm{cart}}$ denotes polar-to-Cartesian resampling and
$\alpha$ is a learnable scalar initialized to zero.
Implementation details of the polar grid and CRRC placement are provided in Appendix~\ref{app:crrc-details}.

\begin{table*}[t]
\caption{
RayIoU~\citep{liu2024sparseocc} results on Occ3D-nuScenes~\citep{tian2024occ3d}.
All methods are trained without camera-visible-mask supervision.
FPS is measured using a single A100 GPU with PyTorch FP32 backend for all experiments.
Baseline results are taken from~\citet{yu2024panoptic, wang2024opus} or the respective original papers.
}
\label{tab:results_occ3d}
\begin{center}

\resizebox{\textwidth}{!}{
\begin{tabular}{l|cc|c|c|ccc|c}
\toprule
Method & Backbone & Input Size &
mIoU(\%)$\uparrow$ &
RayIoU(\%)$\uparrow$ &
RayIoU\textsubscript{1m}(\%)$\uparrow$ &
RayIoU\textsubscript{2m}(\%)$\uparrow$ &
RayIoU\textsubscript{4m}(\%)$\uparrow$ &
FPS \\
\midrule
OccFormer~\citep{zhang2023occformer} & R101 & 960 $\times$ 640 & 21.9 & - & - & - & - & - \\
TPVFormer~\citep{huang2023tpvformer} & R101 & 960 $\times$ 640 & 27.8 & - & - & - & - & - \\
BEVFormer~\citep{li2022bevformer} & R101 & 1600 $\times$ 900 & 23.7 & 32.4 & 26.1 & 32.9 & 38.0 & 3.0 \\
BEVDetOcc-SF~\citep{huang2021bevdet4d} & R50 & 704 $\times$ 384 & 24.3 & 35.2 & 31.2 & 35.9 & 38.4 & 4.4 \\
FB-Occ~\citep{li2023fbbev} & R50 & 704 $\times$ 256 & 31.1 & 39.0 & 33.0 & 40.0 & 44.0 & 10.3 \\
SparseOcc~\citep{liu2024sparseocc} & R50 & 704 $\times$ 256 & 30.6 & 35.1 & 29.1 & 35.8 & 40.3 & 12.5 \\
Panoptic-FlashOcc~\citep{yu2024panoptic} & R50 & 704 $\times$ 256 & 31.6 & 38.5 & 32.8 & 39.3 & 43.4 & 35.6 \\
OPUS~\citep{wang2024opus} & R50 & 704 $\times$ 256 & 36.2 & 41.2 & 34.7 & 42.1 & 46.7 & 7.2 \\
\midrule
ALOcc~\citep{chen2025alocc} & R50 & 704 $\times$ 256 & \underline{38.0} & \underline{43.7} & \underline{37.8} & \underline{44.7} & \underline{48.8} & 6.0 \\
STCOcc~\citep{liao2025stcocc} & R50 & 704 $\times$ 256 & - & 41.7 & 36.2 & 42.7 & 46.4 & - \\
HBEVOcc~\citep{lyu2026hbevocc} & R50 & 704 $\times$ 256 & 36.5 & 41.5 & 36.1 & 42.2 & 46.3 & 4.5 \\
\midrule
\rowcolor{blue!10} \textbf{RayLift (Ours)} & R50 & 704 $\times$ 256 & \textbf{39.2} & \textbf{45.4} & \textbf{39.6} & \textbf{46.4} & \textbf{50.2} & 5.2 \\
\bottomrule
\end{tabular}
}

\end{center}
\end{table*}
\subsection{Visibility-Conditioned Temporal Fusion}
\label{sec:vgf}

A region occluded in the current images may have been visible in an earlier frame, but historical voxel features can also represent regions that were occluded at that time.
We therefore augment each frame's voxel features with predicted visibility to indicate which locations were likely visible in that frame.


Let $\boldsymbol{\rho}_{u,v}\in\Delta^{D-1}$ denote the first-hit depth distribution predicted by the stereo geometry branch at feature-map location $(u,v)$.
We define the ray visibility cue as the predicted probability of reaching depth bin $d$ without encountering a nearer surface:
\begin{equation}
    T_{u,v,d}=1-\sum_{i<d}\rho_{u,v,i}.
    \label{eq:ray-visibility}
\end{equation}
For each frame $t$, we aggregate these cues into a voxel visibility volume
$v_t\in[0,1]^{X\times Y\times Z}$ using the same frustum-to-voxel mapping and concatenate it as an additional feature channel:
\begin{equation}
    \widetilde{\mathbf{V}}_t=
    [\mathbf{V}_t;v_t].
\end{equation}
We then ego-motion-warp the augmented historical features into the current frame and fuse them with the current augmented features through the existing temporal pathway.
Each historical feature thus carries its source-frame visibility cue, allowing temporal fusion to account for whether the corresponding region was likely visible or occluded.
Voxel visibility pooling, gradient detachment, and temporal warping are detailed in Appendix~\ref{app:vgf-details}.


\section{Experiments}
\label{sec:experiments}


\subsection{Experimental Setup}
\label{sec:setup}

\paragraph{Dataset and metrics.}
We evaluate RayLift on Occ3D-nuScenes~\citep{tian2024occ3d}, which contains 700 training and 150 validation scenes with dense semantic occupancy annotations.
The voxel grid covers $[-40,40]\,\mathrm{m}$ in the horizontal plane and $[-1,5.4]\,\mathrm{m}$ vertically at a resolution of $0.4\,\mathrm{m}$, yielding a $200\times200\times16$ grid.
For all main Occ3D-nuScenes experiments, we use only surround-view camera inputs and train without ground-truth camera-visibility masks.
Our primary metric, $\mathrm{RayIoU}$~\citep{liu2024sparseocc}, compares first-hit semantic classes and depths along rays cast from multiple origins sampled along the scene trajectory.
These origins allow evaluation of surfaces occluded in the current images.
We report $\mathrm{RayIoU}_{1\mathrm{m}}$, $\mathrm{RayIoU}_{2\mathrm{m}}$, and $\mathrm{RayIoU}_{4\mathrm{m}}$ at depth-error tolerances of $1$, $2$, and $4\,\mathrm{m}$, respectively, and their mean as $\mathrm{RayIoU}$.
We additionally report voxel $\mathrm{mIoU}$ over the 17 semantic classes on voxels selected by the official camera-visibility mask, which excludes voxels marked as unobserved from the current camera views~\citep{tian2024occ3d}.

\paragraph{Implementation details.}
We implement RayLift on the ALOcc framework~\citep{chen2025alocc}, using a ResNet-50 image backbone, an FPN neck, $704\times256$ input resolution, and a 16-frame temporal configuration.
The stereo geometry branch predicts $D=88$ depth bins over $[1,45)\,\mathrm{m}$ with a spacing of $0.5\,\mathrm{m}$.
MFL uses $G=8$ feature heads and approximates the transport plan using $n_{\mathrm{sink}}=5$ log-domain Sinkhorn iterations with temperature $\tau=1.0$.
CRRC uses a radial kernel size of $5$, dilation $2$, and $180$ azimuth bins, and is inserted after the second and third stages of the 3D backbone.
We train for $12$ epochs using AdamW with a total batch size of $16$ across eight GPUs and evaluate using exponential moving average (EMA) weights.
Further implementation details are provided in Appendix~\ref{app:implementation}.


\subsection{Main Results}
\label{sec:main-results}

\begin{figure*}[t]

\begin{center}
\includegraphics[width=\linewidth]{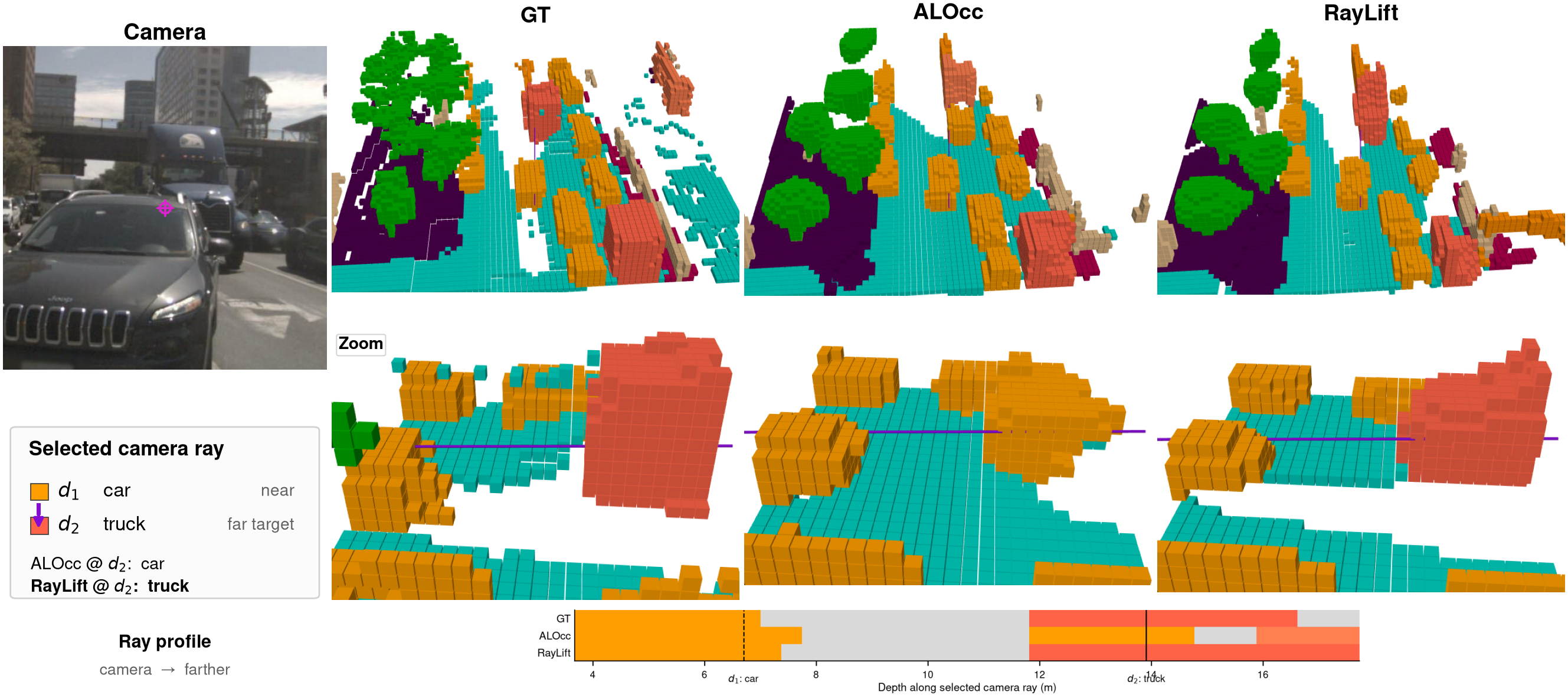}
\end{center}

\caption{
\textbf{Qualitative comparison on a multi-class occluded ray.}
The selected camera ray intersects a nearer car at $d_1$ and a farther truck at $d_2$.
ALOcc predicts the nearer car class again at $d_2$, whereas RayLift recovers the farther truck semantics.
The magenta marker and purple line indicate the selected ray, and the bottom profile shows the corresponding predictions along depth.
}

\label{fig:qualitative}
\end{figure*}

Table~\ref{tab:results_occ3d} compares RayLift with recent camera-only occupancy methods.
RayLift achieves $45.4\,\mathrm{RayIoU}$ and $39.2\,\mathrm{mIoU}$, exceeding ALOcc~\citep{chen2025alocc} by $1.7$ points in overall $\mathrm{RayIoU}$ and $1.8$ points in $\mathrm{RayIoU}_{1\mathrm{m}}$.
Results with camera-visible-mask supervision are reported separately in Appendix~\ref{app:camera-mask-results}.

\paragraph{Additional benchmarks.}
On SurroundOcc~\citep{wei2023surroundocc}, RayLift achieves $35.5$ occupied IoU and $24.3\,\mathrm{mIoU}$, compared with $34.7$ and $24.0$ for ALOcc.
On Occ3D-Waymo~\citep{sun2020waymo,tian2024occ3d}, RayLift achieves $36.6\,\mathrm{mIoU}$, outperforming ALOcc by $6.5$ points.
The Waymo comparison matches ALOcc's backbone, image resolution, temporal configuration, and training and evaluation protocols.
Full benchmark settings and per-class results are provided in Appendices~\ref{app:surroundocc} and~\ref{app:waymo}.

\paragraph{Qualitative results.}
Figure~\ref{fig:qualitative} compares predictions along a selected camera ray intersecting a nearer car at $d_1$ and a farther truck at $d_2$.
ALOcc repeats the car label at $d_2$, whereas RayLift predicts the truck class.
Additional examples are provided in Appendix~\ref{app:qualitative}.


\subsection{Ablations and Analysis}
\label{sec:ablation}

Unless otherwise specified, all ablations follow the main training setup.
All variants in Table~\ref{tab:ablation_components} retain our visibility-conditioned temporal fusion, while scalar lifting follows ALOcc's lifting formulation.

\paragraph{Multi-feature lifting and contextual propagation.}
Table~\ref{tab:ablation_components} evaluates MFL and CRRC.
The scalar-lifting variant without CRRC obtains $43.9\,\mathrm{RayIoU}$.
Enabling MFL together with its frustum supervision improves this score to $44.8$, while enabling CRRC alone yields $44.4$.
Combining both components reaches $45.4$, suggesting that depth-dependent feature mixtures and spatial context provide complementary benefits.
At $\mathrm{RayIoU}_{1\mathrm{m}}$, the complete model improves from $38.2$ to $39.6$.

\paragraph{Routing ablation.}
Table~\ref{tab:routing_analysis} compares three routing rules with the same eight feature heads, affinity-network architecture, supervision, and remaining modules.
Shared softmax averages the head--depth affinities over depth using the normalized lifting masses, applies a softmax over heads, and reuses the resulting mixture at every depth along the ray.
Independent softmax instead applies a separate softmax over heads at each depth.
Both controls achieve $44.2\,\mathrm{RayIoU}$ at the reported precision, compared with $45.4$ for our OT router (Table~\ref{tab:ablation_auxiliary}).
On matched GT-selected multi-class rays, shared softmax, independent softmax, and OT routing have mean effective ranks of $1.00$, $2.21$, and $3.44$, respectively.
The corresponding mean ratios $s_2/s_1$ are $0.000$, $0.232$, and $0.423$, where $s_1$ and $s_2$ are the two largest singular values of the per-ray lifted feature matrix (Table~\ref{tab:routing_analysis}).
Independent softmax already escapes the rank-one restriction, yet its RayIoU matches that of shared softmax at the reported precision.
OT routing achieves higher $\mathrm{RayIoU}$ alongside higher mean effective rank and a larger mean $s_2/s_1$ ratio.

\begin{table}[t]

\caption{
\textbf{Ablation of the two primary design components of RayLift.}
MFL denotes optimal-transport-routed multi-feature lifting, while CRRC denotes causal ray-radial convolution.
All variants retain visibility-conditioned temporal fusion.
The first row uses scalar lifting without CRRC.
Frustum-level semantic supervision is enabled only when MFL is used.
}
\label{tab:ablation_components}

\centering
\small
\setlength{\tabcolsep}{3pt}
\resizebox{\linewidth}{!}{
\begin{tabular}{cc|c|c|ccc}
\toprule
MFL & CRRC &
$\mathrm{mIoU}$ &
$\mathrm{RayIoU}$ &
$\mathrm{RayIoU}_{1\mathrm{m}}$ &
$\mathrm{RayIoU}_{2\mathrm{m}}$ &
$\mathrm{RayIoU}_{4\mathrm{m}}$ \\
\midrule
 & & 38.2 & 43.9 & 38.2 & 44.8 & 48.8 \\
\checkmark & & 38.8 & 44.8 & 39.2 & 45.8 & 49.4 \\
 & \checkmark & 38.8 & 44.4 & 38.5 & 45.3 & 49.2 \\
\checkmark & \checkmark & \textbf{39.2} &
\textbf{45.4} & \textbf{39.6} & \textbf{46.4} & \textbf{50.2} \\
\bottomrule
\end{tabular}
}

\end{table}

\begin{table}[t]

\caption{
\textbf{Ablation of routing, frustum supervision, and temporal visibility conditioning.}
Both softmax variants retain eight feature heads.
Independent softmax computes a separate head mixture at each depth, whereas shared softmax reuses one mixture across all depths of a ray.
}
\label{tab:ablation_auxiliary}

\centering
\small
\setlength{\tabcolsep}{3pt}
\resizebox{\linewidth}{!}{
\begin{tabular}{l|c|c|ccc}
\toprule
Variant &
$\mathrm{mIoU}$ &
$\mathrm{RayIoU}$ &
$\mathrm{RayIoU}_{1\mathrm{m}}$ &
$\mathrm{RayIoU}_{2\mathrm{m}}$ &
$\mathrm{RayIoU}_{4\mathrm{m}}$ \\
\midrule
RayLift & \textbf{39.2} &
\textbf{45.4} & \textbf{39.6} & \textbf{46.4} & \textbf{50.2} \\
w/ independent softmax & 38.4 &
44.2 & 38.1 & 45.1 & 49.3 \\
w/ shared softmax & 38.4 &
44.2 & 38.2 & 45.1 & 49.3 \\
w/o frustum loss & 39.0 &
45.0 & 39.2 & 46.0 & 49.9 \\
w/o visibility fusion & 38.9 &
44.9 & 39.0 & 45.8 & 49.9 \\
\bottomrule
\end{tabular}
}

\end{table}

\paragraph{Frustum supervision and temporal visibility.}
With CRRC and visibility fusion retained, MFL without frustum supervision achieves $45.0\,\mathrm{RayIoU}$ (Table~\ref{tab:ablation_auxiliary}), compared with $44.4$ for scalar lifting (Table~\ref{tab:ablation_components}).
This isolates a $0.6$-point gain from MFL without its auxiliary frustum supervision.
Adding frustum supervision provides a further $0.4$ points.
Removing visibility conditioning from temporal fusion reduces overall $\mathrm{RayIoU}$ from $45.4$ to $44.9$ and $\mathrm{RayIoU}_{1\mathrm{m}}$ from $39.6$ to $39.0$.

\paragraph{Per-ray representation analysis.}
We compare RayLift's lifted features before voxel aggregation at pairs of nearer and farther GT-occupied locations along the same camera ray, using one randomly sampled frame from each of the 150 validation scenes.
We divide these pairs into same-class and different-class groups according to whether the two GT labels agree.
To control for differences in class and depth composition, we match the groups by the farther GT class and the depth bins of both locations.
The average feature cosine similarity is $0.717$ for same-class pairs and $0.676$ for different-class pairs.
Sampling and matching protocols, together with class-pair similarity visualizations, are provided in Appendix~\ref{app:rank-analysis}.

\paragraph{Semantic prediction from frozen lifted features.}
To assess whether depth-dependent feature variation carries useful semantic information, we freeze ALOcc and RayLift and train separate linear and two-layer MLP probes on the training split, using identical probe architectures and optimization settings for both methods.
Each probe predicts the semantic class from a single lifted feature vector before voxel aggregation and 3D contextual processing.
On the validation split, we evaluate nearer--farther GT-occupied pairs along the same camera ray.
We divide pairs according to whether their GT classes agree and reweight the two groups to match the farther GT class and both targets' depth strata.
On different-class pairs (Table~\ref{tab:lift_probes}), RayLift improves farther-target accuracy by $2.53$ and $6.32$ points with the linear and MLP probes, respectively.
The MLP also reduces foreground-class confusion---predicting the nearer target's GT class at the farther target---from $38.97\%$ to $32.01\%$.
Same-class farther-target accuracy decreases by $1.32$ and $0.75$ points, respectively.
These results indicate that different classes along a ray are more readily recovered from RayLift's lifted features, with a tradeoff on same-class pairs.
Further protocol details are provided in Appendix~\ref{app:lift-probes}.

\begin{table}[t]

\caption{
\textbf{Routing accuracy and per-ray feature diversity.}
Feature statistics are computed before voxel aggregation and averaged over the same GT-selected multi-class rays.
Here, $s_1$ and $s_2$ denote the two largest singular values.
}
\label{tab:routing_analysis}

\centering
\small
\setlength{\tabcolsep}{3pt}
\begin{tabular}{lccc}
\toprule
Routing &
$\mathrm{RayIoU}$ &
Effective rank &
$s_2/s_1$ \\
\midrule
Shared softmax      & 44.2 & 1.00 & 0.000 \\
Independent softmax & 44.2 & 2.21 & 0.232 \\
RayLift (OT)        & \textbf{45.4} & \textbf{3.44} & \textbf{0.423} \\
\bottomrule
\end{tabular}

\end{table}
\begin{table}[t]

\caption{
\textbf{Semantic probes on frozen lifted features.}
Results on matched same-class and different-class pairs.
Far: farther-target accuracy; Both: both targets correct; FG: predicting the nearer GT class at the farther target.
}
\label{tab:lift_probes}

\centering
\small
\setlength{\tabcolsep}{3pt}
\begin{tabular}{llcccc}
    \toprule
    & & \multicolumn{3}{c}{Different class}
      & Same class \\
    \cmidrule(lr){3-5}
    \cmidrule(lr){6-6}
    Probe & Method
    & Far $\uparrow$
    & Both $\uparrow$
    & FG $\downarrow$
    & Far $\uparrow$ \\
    \midrule
    Linear & ALOcc
    & 42.82 & 15.21 & 31.66 & \textbf{68.41} \\
    & RayLift
    & \textbf{45.34} & \textbf{15.86} & \textbf{27.02} & 67.09 \\
    \midrule
    MLP & ALOcc
    & 42.65 & 13.74 & 38.97 & \textbf{80.76} \\
    & RayLift
    & \textbf{48.97} & \textbf{18.15} & \textbf{32.01} & 80.01 \\
    \bottomrule
\end{tabular}

\end{table}

\section{Conclusion}
\label{sec:conclusion}

We identified a rank-collapse obstruction in lift-splat occupancy prediction: scalar lifting assigns scaled copies of a single image feature along each camera ray, restricting feature variation across depth before voxel aggregation.
RayLift relaxes this restriction through multi-feature lifting with geometry-conditioned optimal transport routing, complemented by near-to-far spatial propagation and visibility-conditioned temporal fusion.
On Occ3D-nuScenes, RayLift achieves $45.4\,\mathrm{RayIoU}$ and $39.2\,\mathrm{mIoU}$, and exceeds ALOcc by $1.8$ points in $\mathrm{RayIoU}_{1\mathrm{m}}$.
On Occ3D-Waymo, it improves $\mathrm{mIoU}$ over ALOcc by $6.5$ points under matched camera-only settings.
Our analysis and experiments support depth-dependent feature mixtures as a complement to spatial and temporal processing in camera-based 3D occupancy prediction.
\section*{LLM Usage Statement}

We used OpenAI ChatGPT and Codex to assist with language editing and manuscript organization, implementation and debugging of analysis code, feedback on experimental design and interpretation, and preparation of schematic illustrations.
The authors reviewed and verified the final mathematical arguments, implementations, experimental configurations, reported results, and interpretations, and assume full responsibility for the manuscript.

{
    \small
    \bibliographystyle{ieeenat_fullname}
    \bibliography{main}

@String(CVPR= {IEEE Conf. Comput. Vis. Pattern Recog.})

@String(ICCV= {Int. Conf. Comput. Vis.})

@String(ECCV= {Eur. Conf. Comput. Vis.})

@String(NIPS= {Adv. Neural Inform. Process. Syst.})

@String(ICLR = {Int. Conf. Learn. Represent.})

@String(AAAI = {AAAI})

@String(CVPR  = {CVPR})

@String(ICCV  = {ICCV})

@String(ECCV  = {ECCV})

@String(NIPS  = {NeurIPS})

@String(ICLR  = {ICLR})

@inproceedings{caesar2020nuscenes,
    author = {Caesar, Holger and Bankiti, Varun and Lang, Alex H. and Vora, Sourabh and Liong, Venice Erin and Xu, Qiang and Krishnan, Anush and Pan, Yu and Baldan, Giancarlo and Beijbom, Oscar},
    title = {nuScenes: A Multimodal Dataset for Autonomous Driving},
    booktitle = CVPR,
    year = 2020
}

@inproceedings{sun2020waymo,
    author = {Sun, Pei and Kretzschmar, Henrik and Dotiwalla, Xerxes and Chouard, Aurelien and Patnaik, Vijaysai and Tsui, Paul and Guo, James and Zhou, Yin and Chai, Yuning and Caine, Benjamin and Vasudevan, Vijay and Han, Wei and Ngiam, Jiquan and Zhao, Hang and Timofeev, Aleksei and Ettinger, Scott and Krivokon, Maxim and Gao, Amy and Joshi, Aditya and Zhang, Yu and Shlens, Jonathon and Chen, Zhifeng and Anguelov, Dragomir},
    title = {Scalability in Perception for Autonomous Driving: Waymo Open Dataset},
    booktitle = CVPR,
    year = 2020
}

@inproceedings{philion2020lift,
    author = {Jonah Philion and Sanja Fidler},
    title = {Lift, Splat, Shoot: Encoding Images From Arbitrary Camera Rigs by Implicitly Unprojecting to 3D},
    booktitle = ECCV,
    year = 2020
}

@article{huang2021bevdet,
    author = {Huang, Junjie and Huang, Guan and Zhu, Zheng and Yun, Ye and Du, Dalong},
    title = {BEVDet: High-performance Multi-camera 3D Object Detection in Bird-Eye-View},
    journal = {arXiv preprint arXiv:2112.11790},
    year = 2021
}

@article{huang2021bevdet4d,
    author = {Huang, Junjie and Huang, Guan},
    title = {Bevdet4d: Exploit temporal cues in multi-camera 3d object detection},
    journal = {arXiv preprint arXiv:2203.17054},
    year = 2022
}

@inproceedings{li2022bevformer,
    author = {Li, Zhiqi and Wang, Wenhai and Li, Hongyang and Xie, Enze and Sima, Chonghao and Lu, Tong and Qiao, Yu and Dai, Jifeng},
    title = {Bevformer: Learning bird's-eye-view representation from multi-camera images via spatiotemporal transformers},
    booktitle = ECCV,
    year = 2022
}

@inproceedings{li2023bevdepth,
    author = {Li, Yinhao and Ge, Zheng and Yu, Guanyi and Yang, Jinrong and Wang, Zengran and Shi, Yukang and Sun, Jianjian and Li, Zeming},
    title = {Bevdepth: Acquisition of reliable depth for multi-view 3d object detection},
    booktitle = AAAI,
    year = 2023
}

@inproceedings{li2023bevstereo,
    author = {Li, Yinhao and Bao, Han and Ge, Zheng and Yang, Jinrong and Sun, Jianjian and Li, Zeming},
    title = {Bevstereo: Enhancing depth estimation in multi-view 3d object detection with temporal stereo},
    booktitle = AAAI,
    year = 2023
}

@inproceedings{li2023dfa3d,
    author = {Li, Hongyang and Zhang, Hao and Zeng, Zhaoyang and Liu, Shilong and Li, Feng and Ren, Tianhe and Zhang, Lei},
    title = {Dfa3d: 3d deformable attention for 2d-to-3d feature lifting},
    booktitle = ICCV,
    pages = {6684--6693},
    year = 2023
}

@inproceedings{li2023fbbev,
    author = {Li, Zhiqi and Yu, Zhiding and Wang, Wenhai and Anandkumar, Anima and Lu, Tong and Alvarez, Jose M},
    title = {Fb-bev: Bev representation from forward-backward view transformations},
    booktitle = ICCV,
    pages = {6919--6928},
    year = 2023
}

@inproceedings{cao2022monoscene,
    author = {Cao, Anh-Quan and De Charette, Raoul},
    title = {Monoscene: Monocular 3d semantic scene completion},
    booktitle = CVPR,
    year = 2022
}

@article{yu2023flashocc,
    author = {Yu, Zichen and Shu, Changyong and Deng, Jiajun and Lu, Kangjie and Liu, Zongdai and Yu, Jiangyong and Yang, Dawei and Li, Hui and Chen, Yan},
    title = {Flashocc: Fast and memory-efficient occupancy prediction via channel-to-height plugin},
    journal = {arXiv preprint arXiv:2311.12058},
    year = 2023
}

@article{pan2023uniocc,
    author = {Pan, Mingjie and Liu, Li and Liu, Jiaming and Huang, Peixiang and Wang, Longlong and Zhang, Shanghang and Xu, Shaoqing and Lai, Zhiyi and Yang, Kuiyuan},
    title = {{UniOcc}: Unifying Vision-Centric {3D} Occupancy Prediction with Geometric and Semantic Rendering},
    journal = {arXiv preprint arXiv:2306.09117},
    year = {2023}
}

@inproceedings{park2023solofusion,
    author = {Park, Jinhyung and Xu, Chenfeng and Yang, Shijia and Keutzer, Kurt and Kitani, Kris and Tomizuka, Masayoshi and Zhan, Wei},
    title = {Time Will Tell: New Outlooks and A Baseline for Temporal Multi-View {3D} Object Detection},
    booktitle = ICLR,
    year = 2023
}

@inproceedings{huang2023tpvformer,
    author = {Huang, Yuanhui and Zheng, Wenzhao and Zhang, Yunpeng and Zhou, Jie and Lu, Jiwen},
    title = {Tri-perspective view for vision-based 3d semantic occupancy prediction},
    booktitle = CVPR,
    year = 2023
}

@inproceedings{zhang2023occformer,
    author = {Zhang, Yunpeng and Zhu, Zheng and Du, Dalong},
    title = {Occformer: Dual-path transformer for vision-based 3d semantic occupancy prediction},
    booktitle = ICCV,
    year = 2023
}

@inproceedings{tong2023scene,
    author = {Tong, Wenwen and Sima, Chonghao and Wang, Tai and Chen, Li and Wu, Silei and Deng, Hanming and Gu, Yi and Lu, Lewei and Luo, Ping and Lin, Dahua and others},
    title = {Scene as occupancy},
    booktitle = ICCV,
    year = 2023
}

@inproceedings{wang2023openoccupancy,
    author = {Wang, Xiaofeng and Zhu, Zheng and Xu, Wenbo and Zhang, Yunpeng and Wei, Yi and Chi, Xu and Ye, Yun and Du, Dalong and Lu, Jiwen and Wang, Xingang},
    title = {Openoccupancy: A large scale benchmark for surrounding semantic occupancy perception},
    booktitle = ICCV,
    year = 2023
}

@inproceedings{wei2023surroundocc,
    author = {Wei, Yi and Zhao, Linqing and Zheng, Wenzhao and Zhu, Zheng and Zhou, Jie and Lu, Jiwen},
    title = {Surroundocc: Multi-camera 3d occupancy prediction for autonomous driving},
    booktitle = ICCV,
    year = 2023
}

@inproceedings{tian2024occ3d,
    author = {Tian, Xiaoyu and Jiang, Tao and Yun, Longfei and Mao, Yucheng and Yang, Huitong and Wang, Yue and Wang, Yilun and Zhao, Hang},
    title = {Occ3d: A large-scale 3d occupancy prediction benchmark for autonomous driving},
    booktitle = NIPS,
    year = 2023
}

@article{yu2024panoptic,
    author = {Yu, Zichen and Shu, Changyong and Sun, Qianpu and Bian, Yifan and Wei, Xiaobao and Yu, Jiangyong and Liu, Zongdai and Yang, Dawei and Li, Hui and Chen, Yan},
    title = {Panoptic-flashocc: An efficient baseline to marry semantic occupancy with panoptic via instance center},
    journal = {arXiv preprint arXiv:2406.10527},
    year = 2024
}

@inproceedings{pan2024renderocc,
    author = {Pan, Mingjie and Liu, Jiaming and Zhang, Renrui and Huang, Peixiang and Li, Xiaoqi and Xie, Hongwei and Wang, Bing and Liu, Li and Zhang, Shanghang},
    title = {Renderocc: Vision-centric 3d occupancy prediction with 2d rendering supervision},
    booktitle = {2024 IEEE International Conference on Robotics and Automation (ICRA)},
    pages = {12404--12411},
    year = 2024,
    organization = {IEEE}
}

@inproceedings{ye2024cvtocc,
    author = {Ye, Zhangchen and Jiang, Tao and Xu, Chenfeng and Li, Yiming and Zhao, Hang},
    title = {Cvt-occ: Cost volume temporal fusion for 3d occupancy prediction},
    booktitle = ECCV,
    year = 2024
}

@inproceedings{liu2024sparseocc,
    author = {Liu, Haisong and Chen, Yang and Wang, Haiguang and Yang, Zetong and Li, Tianyu and Zeng, Jia and Chen, Li and Li, Hongyang and Wang, Limin},
    title = {Fully sparse 3d occupancy prediction},
    booktitle = ECCV,
    pages = {54--71},
    year = 2024
}

@inproceedings{li2024viewformer,
    author = {Li, Jinke and He, Xiao and Zhou, Chonghua and Cheng, Xiaoqiang and Wen, Yang and Zhang, Dan},
    title = {Viewformer: Exploring spatiotemporal modeling for multi-view 3d occupancy perception via view-guided transformers},
    booktitle = ECCV,
    year = 2024
}

@inproceedings{huang2024gaussianformer,
    author = {Huang, Yuanhui and Zheng, Wenzhao and Zhang, Yunpeng and Zhou, Jie and Lu, Jiwen},
    title = {{GaussianFormer}: Scene as Gaussians for Vision-Based {3D} Semantic Occupancy Prediction},
    booktitle = ECCV,
    year = 2024
}

@inproceedings{ma2024cotr,
    author = {Ma, Qihang and Tan, Xin and Qu, Yanyun and Ma, Lizhuang and Zhang, Zhizhong and Xie, Yuan},
    title = {Cotr: Compact occupancy transformer for vision-based 3d occupancy prediction},
    booktitle = CVPR,
    pages = {19936--19945},
    year = 2024
}

@inproceedings{zhao2024lowrankocc,
    author = {Zhao, Linqing and Xu, Xiuwei and Wang, Ziwei and Zhang, Yunpeng and Zhang, Borui and Zheng, Wenzhao and Du, Dalong and Zhou, Jie and Lu, Jiwen},
    title = {LowRankOcc: tensor decomposition and low-rank recovery for vision-based 3D semantic occupancy prediction},
    booktitle = CVPR,
    year = 2024
}

@inproceedings{liu2024surroundsdf,
    author = {Liu, Lizhe and Wang, Bohua and Xie, Hongwei and Liu, Daqi and Liu, Li and Tian, Zhiqiang and Yang, Kuiyuan and Wang, Bing},
    title = {Surroundsdf: Implicit 3d scene understanding based on signed distance field},
    booktitle = CVPR,
    year = 2024
}

@inproceedings{wang2024opus,
    author = {Wang, Jiabao and Liu, Zhaojiang and Meng, Qiang and Yan, Liujiang and Wang, Ke and Yang, Jie and Liu, Wei and Hou, Qibin and Cheng, Mingming},
    title = {Opus: Occupancy prediction using a sparse set},
    booktitle = NIPS,
    year = 2024
}

@inproceedings{liao2025stcocc,
    author = {Liao, Zhimin and Wei, Ping and Chen, Shuaijia and Wang, Haoxuan and Ren, Ziyang},
    title = {Stcocc: Sparse spatial-temporal cascade renovation for 3d occupancy and scene flow prediction},
    booktitle = CVPR,
    year = 2025
}

@inproceedings{huang2025gaussianformer2,
    author = {Huang, Yuanhui and Thammatadatrakoon, Amonnut and Zheng, Wenzhao and Zhang, Yunpeng and Du, Dalong and Lu, Jiwen},
    title = {{GaussianFormer-2}: Probabilistic Gaussian Superposition for Efficient {3D} Occupancy Prediction},
    booktitle = CVPR,
    year = 2025
}

@inproceedings{chen2025alocc,
    author = {Chen, Dubing and Fang, Jin and Han, Wencheng and Cheng, Xinjing and Yin, Junbo and Xu, Chenzhong and Khan, Fahad Shahbaz and Shen, Jianbing},
    title = {Alocc: adaptive lifting-based 3d semantic occupancy and cost volume-based flow prediction},
    booktitle = ICCV,
    year = 2025
}

@article{lyu2026hbevocc,
    author = {Lyu, Chuandong and Li, Wenkai and Liao, Iman Yi and Ding, Feng and Liu, Hao and Zhou, Hongchao},
    title = {HBEVOcc: Height-Aware Bird's-Eye-View Representation for 3D Occupancy Prediction from Multi-Camera Images},
    journal = {Sensors},
    volume = {26},
    number = {3},
    pages = {934},
    year = {2026},
    doi = {10.3390/s26030934}
}

@inproceedings{zhu2026drocc,
    author = {Zhu, Xubo and Zhang, Haoyang and He, Fei and Wu, Rui and Shan, Yanhu and Yang, Wen and Yu, Huai},
    title = {Dr. Occ: Depth-and Region-Guided 3D Occupancy from Surround-View Cameras for Autonomous Driving},
    booktitle = CVPR,
    year = 2026
}

@inproceedings{cuturi2013sinkhorn,
    author = {Cuturi, Marco},
    title = {{Sinkhorn} Distances: Lightspeed Computation of Optimal Transport},
    booktitle = NIPS,
    year = 2013
}

@inproceedings{min2025s2m2,
    author = {Junhong Min and Youngpil Jeon and Jimin Kim and Minyong Choi},
    title = {{S\textsuperscript{2}M\textsuperscript{2}}: Scalable Stereo Matching Model for Reliable Depth Estimation},
    booktitle = ICCV,
    year = 2025
}

@inproceedings{li2023voxformer,
    author = {Li, Yiming and Yu, Zhiding and Choy, Christopher and Xiao, Chaowei and Alvarez, Jose M. and Fidler, Sanja and Feng, Chen and Anandkumar, Anima},
    title = {{VoxFormer}: Sparse Voxel Transformer for Camera-Based {3D} Semantic Scene Completion},
    booktitle = CVPR,
    year = 2023
}

@article{miao2023occdepth,
    author = {Miao, Ruihang and Liu, Weizhou and Chen, Mingrui and Gong, Zheng and Xu, Weixin and Hu, Chen and Zhou, Shuchang},
    title = {{OccDepth}: A Depth-Aware Method for {3D} Semantic Scene Completion},
    journal = {arXiv preprint arXiv:2302.13540},
    year = 2023
}

@inproceedings{zhou2023matrixvt,
    author = {Zhou, Hongyu and Ge, Zheng and Li, Zeming and Zhang, Xiangyu},
    title = {{MatrixVT}: Efficient Multi-Camera to {BEV} Transformation for {3D} Perception},
    booktitle = ICCV,
    year = 2023
}

@inproceedings{jiang2024symphonies,
    author = {Jiang, Haoyi and Cheng, Tianheng and Gao, Naiyu and Zhang, Haoyang and Lin, Tianwei and Liu, Wenyu and Wang, Xinggang},
    title = {Symphonize {3D} Semantic Scene Completion with Contextual Instance Queries},
    booktitle = CVPR,
    year = 2024
}

@inproceedings{hou2024fastocc,
    author = {Hou, Jiawei and Li, Xiaoyan and Guan, Wenhao and Zhang, Gang and Feng, Di and Du, Yuheng and Xue, Xiangyang and Pu, Jian},
    title = {{FastOcc}: Accelerating {3D} Occupancy Prediction by Fusing the {2D} Bird's-Eye View and Perspective View},
    booktitle = {2024 IEEE International Conference on Robotics and Automation (ICRA)},
    year = 2024
}

@inproceedings{wang2024panoocc,
    author = {Wang, Yuqi and Chen, Yuntao and Liao, Xingyu and Fan, Lue and Zhang, Zhaoxiang},
    title = {{PanoOcc}: Unified Occupancy Representation for Camera-Based {3D} Panoptic Segmentation},
    booktitle = CVPR,
    year = 2024
}

@inproceedings{lu2024octreeocc,
    author = {Lu, Yuhang and Zhu, Xinge and Wang, Tai and Ma, Yuexin},
    title = {{OctreeOcc}: Efficient and Multi-Granularity Occupancy Prediction Using Octree Queries},
    booktitle = NIPS,
    year = 2024
}

@inproceedings{shi2024osp,
    author = {Shi, Yiang and Cheng, Tianheng and Zhang, Qian and Liu, Wenyu and Wang, Xinggang},
    title = {Occupancy as Set of Points},
    booktitle = ECCV,
    year = 2024
}

@inproceedings{he2025gsdocc,
    author = {He, Yulin and Chen, Wei and Wang, Siqi and Xun, Tianci and Tan, Yusong},
    title = {Achieving Speed-Accuracy Balance in Vision-Based {3D} Occupancy Prediction via Geometric-Semantic Disentanglement},
    booktitle = AAAI,
    year = 2025
}
}

\clearpage
\onecolumn
\iftoggle{cvprfinal}{}{\setcounter{page}{1}}

\begingroup
  \renewcommand{\twocolumn}[1][]{#1\par}
  \maketitlesupplementary
\endgroup

\appendix
\section{Additional Theoretical Details}
\label{app:theory-proofs}

This appendix provides the formal details supporting the rank-collapse analysis in Sec.~\ref{sec:theory}.
We first state the rank-one structure and on-ray collinearity induced by scalar lifting, then provide the assumptions and proofs underlying Sec.~\ref{sec:bound} and Sec.~\ref{sec:context-burden}.


\subsection{Rank-One Structure of Scalar Lifting}
\label{app:rank-one}

From Eq.~\ref{eq:lift}, the per-ray slice $\mathbf{L}_{u,v,:}\in\mathbb{R}^{D\times C}$ can be expressed as
\begin{equation}
    \mathbf{L}_{u,v,:}
    =\mathbf{w}_{u,v}\,\mathbf{f}_{u,v}^{\top},
    \qquad
    \operatorname{rank}(\mathbf{L}_{u,v,:})\leq 1.
    \label{eq:rank-one}
\end{equation}
Every row is a scalar multiple of the same image feature, so the per-ray slice has rank at most one.

\begin{corollary}[On-ray collinearity]
\label{cor:on-ray-direction}
For any depth $d$ with $w_{u,v,d}>0$ and $\mathbf{f}_{u,v}\neq\mathbf{0}$,
\begin{equation}
    \frac{\mathbf{L}_{u,v,d}}
         {\lVert\mathbf{L}_{u,v,d}\rVert}=
    \frac{\mathbf{f}_{u,v}}
         {\lVert\mathbf{f}_{u,v}\rVert}.
    \label{eq:on-ray-direction}
\end{equation}
Hence, the normalized lifted features are identical at all positive-mass depths along the same ray.
\end{corollary}


\subsection{Lifting-Stage Class-Order Invariance}
\label{app:proof-semantic-invariance}

For shared class weight vectors $\mathbf{c}_k\in\mathbb{R}^{C}$, define the feature-dependent lifting-stage scores
\begin{equation}
    s^{\mathrm{lift}}_{u,v,d,k}:=
    \langle\mathbf{L}_{u,v,d},\mathbf{c}_k\rangle=
    w_{u,v,d}\,\langle\mathbf{f}_{u,v},\mathbf{c}_k\rangle.
\end{equation}

\begin{proposition}[Depth-wise invariance of feature-dependent class ordering]
\label{prop:semantic-invariance}
For any two classes $a,b$ and any depth with $w_{u,v,d}>0$,
\begin{equation}
    \operatorname{sign}\left(
        s^{\mathrm{lift}}_{u,v,d,a}-
        s^{\mathrm{lift}}_{u,v,d,b}
    \right)=
    \operatorname{sign}\left(
        \langle
            \mathbf{f}_{u,v},
            \mathbf{c}_a-\mathbf{c}_b
        \rangle
    \right).
\end{equation}
Hence, all positive-mass depths preserve the same feature-dependent class ordering.
\end{proposition}

\begin{proof}
Scalar lifting gives
\begin{equation}
    s^{\mathrm{lift}}_{u,v,d,a}-
    s^{\mathrm{lift}}_{u,v,d,b}=
    w_{u,v,d}\,\langle
        \mathbf{f}_{u,v},
        \mathbf{c}_a-\mathbf{c}_b
    \rangle.
    \label{eq:app-semantic-margin}
\end{equation}
Multiplication by $w_{u,v,d}>0$ preserves the sign, proving the result.
\end{proof}

This result concerns feature-dependent lifting-stage scores.
Class-dependent biases can change the ordering of full scores as the lifting weights vary.
The separation bound in Proposition~\ref{prop:divergence} includes such biases because they cancel when comparing class margins across depths.


\subsection{Scope of the Backbone and Patch Assumptions}
\label{app:backbone-scope}

\begin{assumption}[Shared local Lipschitz backbone]
\label{ass:lipschitz}
For each depth $d$, let $P_{d}\in\mathbb{R}^{M\times C}$ denote a bounded, center-aligned local patch around the ego-grid voxel intersected by ray $(u,v)$ at depth $d$.
The downstream 3D backbone applies the same location-independent map
\begin{equation}
    \phi\colon
    \mathbb{R}^{M\times C}\to\mathbb{R}^{C},
\end{equation}
to each patch $P_{d}$.
We assume that $\phi$ is $L_{g}$-Lipschitz for some $L_{g}>0$:
\begin{equation}
    \lVert\phi(P)-\phi(P')\rVert\leq
    L_{g}\,\lVert P-P'\rVert_{F}.
    \label{eq:app-lipschitz}
\end{equation}
\end{assumption}

For notational simplicity, we use the same feature dimension $C$ for the lifted and downstream representations.
This assumption captures convolutional occupancy backbones with bounded receptive fields and shared weights.
A finite composition of local convolutions with bounded operator norms, pointwise Lipschitz nonlinearities, and residual blocks defines such a map with a finite Lipschitz constant.
Fixed normalization statistics at inference time can be absorbed into $\phi$, while operations whose statistics depend globally on the spatial domain fall outside the scope of this local assumption.

Although the patches are indexed by the frustum ray and depth $(u,v,d)$, $P_d$ denotes the corresponding neighborhood after splatting into the ego-centric voxel grid.
The analysis requires only that the patches at different depths be represented in the same relative coordinate frame and processed by the same map $\phi$.

\paragraph{Class scores.}
Consistent with Eq.~\ref{eq:class-score}, the downstream classifier assigns
\begin{equation}
    s_{u,v,d,k}=
    \langle\phi(P_d),\mathbf{c}_k\rangle+b_k,\qquad
    \mathbf{c}_k\in\mathbb{R}^{C},
    \quad b_k\in\mathbb{R}.
\end{equation}
The classifier weights and biases are shared across depths.
The feature-dependent lifting-stage scores used in Proposition~\ref{prop:semantic-invariance} are defined separately in Appendix~\ref{app:proof-semantic-invariance}.

\paragraph{Target-ray and off-ray decomposition.}
For the contextual analysis, we consider pre-backbone patches formed by additive splatting of lifted ray features and decompose each patch as
\begin{equation}
    P_{d}=P^{\mathrm{ray}}_{d}+P^{\mathrm{off}}_{d},
    \label{eq:app-patch-decomposition}
\end{equation}
where $P^{\mathrm{ray}}_{d}\in\mathbb{R}^{M\times C}$ collects contributions originating from the target ray $(u,v)$ and
$P^{\mathrm{off}}_{d}\in\mathbb{R}^{M\times C}$ collects contributions from all remaining rays.

Under scalar lifting, every contribution from the target ray is proportional to $\mathbf{f}_{u,v}$.
Hence there exists a vector $\boldsymbol{\alpha}_{d}\in\mathbb{R}^{M}$, determined by the depth weights and splatting locations, such that
\begin{equation}
    P^{\mathrm{ray}}_{d}=
    \boldsymbol{\alpha}_{d}\,\mathbf{f}^{\top}_{u,v}.
    \label{eq:app-ray-patch}
\end{equation}
Even when multiple samples from the target ray contribute to the local patch, their contributions remain in $\operatorname{span}\{\mathbf{f}_{u,v}\}$.


\subsection{Proof of Proposition~\ref{prop:divergence}}
\label{app:proof-divergence}

Let
\begin{equation}
    m_{a,b}(d):=
    s_{u,v,d,a}-s_{u,v,d,b}=
    \langle
        \phi(P_{d}),\mathbf{c}_{a}-\mathbf{c}_{b}
    \rangle+b_a-b_b.
    \label{eq:app-margin}
\end{equation}
Suppose
\begin{equation}
    m_{a,b}(d_{1})\geq\gamma,
    \qquad
    m_{a,b}(d_{2})\leq-\gamma.
\end{equation}
Then
\begin{equation}
    m_{a,b}(d_{1})-m_{a,b}(d_{2})\geq
    2\gamma.
    \label{eq:app-margin-change}
\end{equation}
Using Eq.~\ref{eq:app-margin},
\begin{align}
    2\gamma
    &\leq\langle
        \phi(P_{d_{1}})-\phi(P_{d_{2}}),
        \mathbf{c}_{a}-\mathbf{c}_{b}
    \rangle\\
    &\leq\lVert
        \phi(P_{d_{1}})-\phi(P_{d_{2}})
    \rVert\,\lVert
        \mathbf{c}_{a}-\mathbf{c}_{b}
    \rVert,
\end{align}
where the second inequality follows from Cauchy--Schwarz.
Therefore,
\begin{equation}
    \lVert
        \phi(P_{d_{1}})-\phi(P_{d_{2}})
    \rVert\geq
    \frac{
        2\gamma
    }{
        \lVert\mathbf{c}_{a}-\mathbf{c}_{b}\rVert
    },
\end{equation}
which proves the first inequality in Proposition~\ref{prop:divergence}.

By Assumption~\ref{ass:lipschitz},
\begin{equation}
    \lVert
        \phi(P_{d_{1}})-\phi(P_{d_{2}})
    \rVert\leq
    L_{g}\,\lVert P_{d_{1}}-P_{d_{2}}\rVert_{F}.
\end{equation}
Combining the two inequalities gives
\begin{equation}
    \lVert P_{d_{1}}-P_{d_{2}}\rVert_{F}\geq
    \frac{
        2\gamma
    }{
        L_g\,\lVert\mathbf{c}_{a}-\mathbf{c}_{b}\rVert
    }=\Delta_{\mathrm{req}},
\end{equation}
which proves Eq.~\ref{eq:bound}.


\subsection{Proof of Corollary~\ref{cor:context-directions}}
\label{app:proof-context-burden}

We now connect the patch-separation requirement of Proposition~\ref{prop:divergence} to the directional restriction imposed by rank-one lifting.

For $\mathbf{f}_{u,v}\neq\mathbf{0}$, define the orthogonal projections
\begin{equation}
    \Pi_{u,v}:=\frac{
        \mathbf{f}_{u,v}\,\mathbf{f}_{u,v}^{\top}
    }{
        \lVert\mathbf{f}_{u,v}\rVert^{2}
    },\qquad
    \Pi^{\perp}_{u,v}:=
    I-\Pi_{u,v}.
    \label{eq:app-projectors}
\end{equation}
They satisfy
\begin{equation}
    \Pi^{\top}_{u,v}=\Pi_{u,v},\qquad
    \Pi^{2}_{u,v}=\Pi_{u,v},\qquad
    \Pi_{u,v}\,\Pi^{\perp}_{u,v}=0.
\end{equation}

Let $\Delta P:=P_{d_{1}}-P_{d_{2}}$.
We decompose this difference as 
\begin{equation}
    \Delta P=
    \Delta P\,\Pi_{u,v}+
    \Delta P\,\Pi^{\perp}_{u,v}.
\end{equation}
The two terms are orthogonal under the Frobenius inner product:
\begin{equation}
    \lVert\Delta P\rVert^{2}_{F}=
    \lVert\Delta P\,\Pi_{u,v}\rVert^{2}_{F}+
    \lVert\Delta P\,\Pi^{\perp}_{u,v}\rVert^{2}_{F}.
    \label{eq:app-directional-decomposition}
\end{equation}

Define
\begin{equation}
    \Delta_{\parallel}:=\lVert
        \Delta P\,\Pi_{u,v}
    \rVert_{F}.
\end{equation}
Proposition~\ref{prop:divergence} gives
\begin{equation}
    \lVert\Delta P\rVert_{F}\geq
    \Delta_{\mathrm{req}}.
\end{equation}
Substituting into Eq.~\ref{eq:app-directional-decomposition} therefore yields
\begin{align}
    \lVert
        \Delta P\,\Pi^{\perp}_{u,v}
    \rVert^{2}_{F}
    &=\lVert\Delta P\rVert^{2}_{F}-
    \Delta^{2}_{\parallel}\\
    &\geq\Delta^{2}_{\mathrm{req}}-
    \Delta^{2}_{\parallel}.
\end{align}
Since the left-hand side is nonnegative,
\begin{equation}
    \lVert
        \Delta P\,\Pi^{\perp}_{u,v}
    \rVert_{F}\geq
    \sqrt{
        \left[
            \Delta^{2}_{\mathrm{req}}-
            \Delta^{2}_{\parallel}
        \right]_{+}
    }.
    \label{eq:app-directional-bound}
\end{equation}

It remains to identify the source of this orthogonal variation.
From Eq.~\ref{eq:app-ray-patch},
\begin{equation}
    P^{\mathrm{ray}}_{d}\,\Pi^{\perp}_{u,v}=
    \boldsymbol{\alpha}_{d}\,
    \mathbf{f}_{u,v}^{\top}\,
    \Pi^{\perp}_{u,v}=0,
    \label{eq:app-ray-null}
\end{equation}
because $\mathbf{f}^{\top}_{u,v}\,\Pi^{\perp}_{u,v}=0$.
Using the decomposition in Eq.~\ref{eq:app-patch-decomposition},
\begin{align}
    \Delta P\,\Pi^{\perp}_{u,v}
    &=\left[
        (
            P^{\mathrm{ray}}_{d_{1}}-
            P^{\mathrm{ray}}_{d_{2}}
        )+(
            P^{\mathrm{off}}_{d_{1}}-
            P^{\mathrm{off}}_{d_{2}}
        )
    \right]\,\Pi^{\perp}_{u,v}\\
    &=(
        P^{\mathrm{off}}_{d_{1}}-
        P^{\mathrm{off}}_{d_{2}}
    )\,\Pi^{\perp}_{u,v}.
    \label{eq:app-context-projection}
\end{align}
Combining Eq.~\ref{eq:app-context-projection} with Eq.~\ref{eq:app-directional-bound} gives
\begin{equation}
    \lVert
        (
            P^{\mathrm{off}}_{d_{1}}-
            P^{\mathrm{off}}_{d_{2}}
        )\,\Pi^{\perp}_{u,v}
    \rVert_{F}\geq
    \sqrt{
        \left[
            \Delta^{2}_{\mathrm{req}}-
            \Delta^{2}_{\parallel}
        \right]_{+}
    },
\end{equation}
which proves Corollary~\ref{cor:context-directions}.

\paragraph{Interpretation and scope.}
The corollary depends on how much of the difference between the two input patches is aligned with $\mathbf{f}_{u,v}$.
This includes contributions from both the target ray and surrounding rays.
If $\Delta_{\parallel}\geq\Delta_{\mathrm{req}}$, the lower bound on orthogonal variation becomes zero.
However, satisfying the required patch separation is only a necessary condition for a class-order reversal and does not contradict the lifting-stage invariance established in Proposition~\ref{prop:semantic-invariance}.

When $\Delta_{\parallel}<\Delta_{\mathrm{req}}$, additional orthogonal variation is necessary.
Since scalar lifting cannot supply this variation along the target ray, it must originate from off-ray contributions.

\section{RayLift Module Details}
\label{app:raylift-details}

This appendix provides the complete architectural details of the three RayLift components introduced in Sec.~\ref{sec:method}.
We first describe the feature-head construction and geometry-conditioned optimal-transport routing used by multi-feature lifting, then detail the causal ray-radial branch and visibility-conditioned temporal fusion.

\subsection{Optimal-Transport-Routed Multi-Feature Lifting}
\label{app:mfl-details}

This subsection details the feature-head construction, geometry-conditioned routing, and numerical solution of the optimal-transport problem introduced in Sec.~\ref{sec:mfl}.


\paragraph{Feature heads and routing queries.}
Given an image feature $\mathbf{f}_{u,v}\in\mathbb{R}^{C}$, MFL generates $G$ feature heads, with $G=8$ in the default configuration:
\begin{equation}
    \mathbf{F}^{(g)}_{u,v}
    =\Phi_g(\mathbf{f}_{u,v})\in\mathbb{R}^{C},
    \qquad g=1,\ldots,G,
\end{equation}
where $\Phi_g$ denotes the learned $1\times1$ projection for head $g$.
The heads are implemented through a single joint projection whose output is reshaped along the head dimension.

Each feature head is then mapped to an image-conditioned routing query:
\begin{equation}
    \mathbf{q}_{u,v,g}
    =Q(\mathbf{F}^{(g)}_{u,v})+\mathbf{e}_{g},
    \label{eq:app-routing-query}
\end{equation}
where $Q:\mathbb{R}^{C}\rightarrow\mathbb{R}^{C_q}$ is a shared two-layer $1\times1$ projection with a GELU activation, $C_q=64$, and $\mathbf{e}_{g}\in\mathbb{R}^{C_q}$ is a learned embedding for head $g$.


\paragraph{Geometry-conditioned routing keys.}
The stereo geometry branch predicts depth logits $\ell_{u,v,d}$ from the image features and stereo cost volume.
Applying a softmax over the $D$ depth bins gives
\begin{equation}
    \rho_{u,v,d}=
    \operatorname{softmax}_{d}(\ell_{u,v,d}),
\end{equation}
where $\boldsymbol{\rho}_{u,v}\in\Delta^{D-1}$ is the predicted depth distribution.
Following ALOcc~\citep{chen2025alocc}, the geometry branch also predicts occlusion-transfer weights $\mathbf{o}_{u,v}$.
These weights transform the first-hit depth distribution $\boldsymbol{\rho}_{u,v}$ into non-negative lifting masses $\boldsymbol{\sigma}_{u,v}\in\mathbb{R}_{+}^{D}$, which control the contribution at each depth in Eq.~\ref{eq:routed-lift}.

We normalize these lifting masses to obtain the depth marginal
\begin{equation}
    \nu_{u,v,d}=
    \frac{\sigma_{u,v,d}}
         {\sum_{d'=1}^{D}\sigma_{u,v,d'}}.
    \label{eq:app-depth-marginal}
\end{equation}
Let $z_d$ denote the metric center of depth bin $d$.
We compute the expected depth under this marginal as
\begin{equation}
    \bar{z}_{u,v}=
    \sum_{d=1}^{D}\nu_{u,v,d}\,z_d.
    \label{eq:app-expected-depth}
\end{equation}
The relative metric depth $z_d-\bar{z}_{u,v}$ is encoded using Fourier features to obtain $\mathbf{r}_{u,v,d}\in\mathbb{R}^{16}$.
We additionally project the occlusion-transfer weights $\mathbf{o}_{u,v}$ into a ray-level geometry feature $\mathbf{c}_{u,v}\in\mathbb{R}^{31}$.

Each depth key combines its predicted depth logit, the ray-level geometry feature, and its relative metric depth:
\begin{equation}
    \mathbf{k}_{u,v,d}=
    E_{\mathrm{geo}}
    \left(
        [\ell_{u,v,d};
        \mathbf{c}_{u,v};
        \mathbf{r}_{u,v,d}]
    \right)\in\mathbb{R}^{C_q},
    \label{eq:app-routing-key}
\end{equation}
where $[\cdot;\cdot]$ denotes concatenation and $E_{\mathrm{geo}}$ is a shared two-layer $1\times1$ projection with a GELU activation.
The geometry inputs to the router are detached from the geometry branch.


\paragraph{Affinity construction and transport routing.}
Given the image-conditioned queries $\mathbf{q}_{u,v,g}$ and geometry-conditioned depth keys $\mathbf{k}_{u,v,d}$, we compute their compatibility as
\begin{equation}
    A_{u,v,g,d}=
    \frac{s_A}{\sqrt{C_q}}
    \langle\mathbf{q}_{u,v,g},\mathbf{k}_{u,v,d}\rangle,
    \label{eq:app-routing-affinity}
\end{equation}
where $s_A>0$ is a learnable affinity scale.
These affinities form $\mathbf{A}_{u,v}\in\mathbb{R}^{G\times D}$.

We approximate the optimal-transport solution in Eq.~\ref{eq:ot} using the depth marginal $\boldsymbol{\nu}_{u,v}$ defined in Eq.~\ref{eq:app-depth-marginal} and the uniform head marginal $\mu_g=1/G$.
The transport entropy is defined as
\begin{equation}
    H(\boldsymbol{\Gamma})=
    -\sum_{g=1}^{G}\sum_{d=1}^{D}
    \Gamma_{u,v,g,d}\log\Gamma_{u,v,g,d}.
\end{equation}
We use a transport temperature of $\tau=1.0$.

With a finite number of Sinkhorn iterations, the computed column sums need not exactly match the prescribed depth marginal.
We therefore normalize each depth column using its computed mass:
\begin{equation}
    p_{u,v}(g\mid d)=
    \frac{\Gamma_{u,v,g,d}}
         {\sum_{g'=1}^{G}\Gamma_{u,v,g',d}+\epsilon},
    \label{eq:app-conditional-routing}
\end{equation}
where $\epsilon=10^{-6}$ provides numerical stability.
For an exact transport plan and $\epsilon=0$, this recovers Eq.~\ref{eq:conditional-routing} at positive-mass depths.


\paragraph{Log-domain Sinkhorn solver.}
We approximate the transport plan in Eq.~\ref{eq:ot} using five log-domain Sinkhorn iterations, following S\textsuperscript{2}M\textsuperscript{2}~\cite{min2025s2m2} with our head and depth marginals.
Let
\begin{equation}
    \mathbf{Z}_{u,v}=
    \frac{\mathbf{A}_{u,v}}{\tau}.
\end{equation}
For each ray, we initialize the log-domain scaling vectors
$\mathbf{a}\in\mathbb{R}^{G}$ and
$\mathbf{b}\in\mathbb{R}^{D}$ to zero.
We then iteratively update
\begin{align}
    b_d
    &\leftarrow
    \log(\nu_{u,v,d}+\epsilon)-
    \operatorname{LSE}_{g}(Z_{u,v,g,d}+a_g),
    \label{eq:app-sinkhorn-col}\\
    a_g
    &\leftarrow
    \log(\mu_g+\epsilon)-
    \operatorname{LSE}_{d}(Z_{u,v,g,d}+b_d),
    \label{eq:app-sinkhorn-row}
\end{align}
where $\operatorname{LSE}$ denotes log-sum-exp over the indicated dimension.
The two updates alternately move the transport plan toward the prescribed depth and head marginals.
After the final iteration, we obtain the approximate transport plan
\begin{equation}
    \Gamma_{u,v,g,d}=
    \exp(Z_{u,v,g,d}+a_g+b_d).
    \label{eq:app-sinkhorn-plan}
\end{equation}

\subsection{Causal Ray-Radial Convolution}
\label{app:crrc-details}

This subsection details the polar-grid construction, causal radial convolution, and residual integration of CRRC introduced in Sec.~\ref{sec:crrc}.


\paragraph{Polar grid construction.}
Let $\mathbf{V}\in\mathbb{R}^{C\times X\times Y\times Z}$ denote the ego-centric Cartesian voxel feature volume, with $C$ feature channels and Cartesian grid dimensions $X$, $Y$, and $Z$.
We construct a polar grid centered at the ego vehicle with $N_\theta=180$ uniformly spaced azimuth bins and $N_R$ radial bins covering the horizontal spatial extent.
The radial grid is uniformly sampled from zero to $r_{\max}=\sqrt{(X/2)^2+(Y/2)^2}$ in voxel-grid units, with $N_R=\operatorname{round}(r_{\max})+1$.
For radial bin $n$ and azimuth bin $m$, we obtain the corresponding Cartesian coordinates as $x_{n,m}=(X-1)/2+r_n\cos\theta_m$ and $y_{n,m}=(Y-1)/2+r_n\sin\theta_m$.
Each height plane is then sampled independently:
\begin{equation}
    \mathbf{P}_{:,n,m,z}=
    \operatorname{Bilinear}
    \left(
        \mathbf{V}_{:,:,:,z},x_{n,m},y_{n,m}
    \right).
    \label{eq:app-polar-sampling}
\end{equation}
After causal radial convolution, the processed polar features $\mathbf{P}'$ are mapped back to the Cartesian grid:
\begin{equation}
    [\mathcal{S}_{\mathrm{cart}}(\mathbf{P}')]_{:,i,j,z}=
    \operatorname{Bilinear}
    \left(
        \mathbf{P}'_{:,:,:,z},
        r_{i,j},\theta_{i,j}
    \right),
    \label{eq:app-cart-sampling}
\end{equation}
where $(i,j)$ indexes a Cartesian grid cell and $(r_{i,j},\theta_{i,j})$ denotes its corresponding polar coordinates.
Here, bilinear sampling includes conversion from polar coordinates to fractional indices on the polar grid.
Both resampling operations use fixed sampling grids and are differentiable with respect to the input features.
The resampled features are added residually to $\mathbf{V}$ to obtain $\mathbf{V}_{\mathrm{out}}$ as in Eq.~\ref{eq:rezero}.


\paragraph{Causal radial operator.}
For every azimuth--height pair, we apply a one-dimensional causal convolution along radius with kernel size $K=5$ and dilation $\delta=2$:
\begin{equation}
    \mathbf{P}'_{:,n,m,z}=
    \psi\left(
        \sum_{k=0}^{K-1}
        \mathbf{W}_{k}
        \mathbf{P}_{:,n-k\delta,m,z}
    \right),
    \label{eq:app-causal-radial}
\end{equation}
where $\mathbf{W}_k$ are learnable channel-mixing weights and $\psi$ denotes normalization followed by activation.
Indices with $n-k\delta<0$ are zero padded.
The radial convolution therefore aggregates features only from bins $n'\leq n$ at the same azimuth and height, providing a directed near-to-far pathway.

\subsection{Visibility-Conditioned Temporal Fusion}
\label{app:vgf-details}

This subsection details the construction of voxel-level visibility cues and their integration into the temporal fusion pathway introduced in Sec.~\ref{sec:vgf}.


\paragraph{Voxel visibility construction.}
For each frame $t$, a feature-map location $(u,v)$ and depth bin $d$ in camera $c$ define a 3D sample along the corresponding camera ray.
We map these samples from all cameras into the ego-centric voxel grid.
Let $\mathcal{I}_t(\mathbf{x})$ denote the set of indices $(c,u,v,d)$ whose samples fall inside voxel $\mathbf{x}$.
Using the ray visibility cue $T_{c,u,v,d}$ defined in Eq.~\ref{eq:ray-visibility}, we assign each voxel the mean visibility of its contributing samples:
\begin{equation}
    v_t(\mathbf{x})=
    \frac{
        \sum_{(c,u,v,d)\in\mathcal{I}_t(\mathbf{x})}
        T_{c,u,v,d}
    }{
        \max\left(|\mathcal{I}_t(\mathbf{x})|,1\right)
    }.
    \label{eq:app-voxel-visibility}
\end{equation}
Voxels receiving no projected points are assigned zero visibility.


\paragraph{Temporal warping and fusion.}
We detach the visibility cue from the geometry branch and concatenate it with the corresponding voxel feature:
\begin{equation}
    \widetilde{\mathbf{V}}_{t}=[
        \mathbf{V}_{t};
        \operatorname{stopgrad}(v_t)
    ].
    \label{eq:app-visibility-concat}
\end{equation}
Let $\mathcal{W}_{t-k\rightarrow t}$ denote ego-motion warping from the historical frame into the current ego coordinate system.
Feature and visibility channels are warped jointly:
\begin{equation}
    \widehat{\mathbf{V}}_{t-k\rightarrow t}=
    \mathcal{W}_{t-k\rightarrow t}
    \left(
        \widetilde{\mathbf{V}}_{t-k}
    \right).
    \label{eq:app-history-warp}
\end{equation}
The temporal fusion network then receives the current voxel representation
together with the aligned historical volumes:
\begin{equation}
    \mathbf{V}^{\mathrm{fused}}_{t}=
    \mathcal{F}_{\mathrm{temp}}
    \left(
        \widetilde{\mathbf{V}}_{t},
        \left\{
            \widehat{\mathbf{V}}_{t-k\rightarrow t}
        \right\}_{k=1}^{N_{\mathrm{hist}}}
    \right),
    \label{eq:app-temporal-fusion}
\end{equation}
where $N_{\mathrm{hist}}$ is the number of historical frames and $\mathcal{F}_{\mathrm{temp}}$ denotes the base temporal fusion operator.

\section{Implementation and Training Details}
\label{app:implementation}

This appendix specifies the benchmark configurations and training settings used in Sec.~\ref{sec:experiments}.
Module-specific details are provided in Appendix~\ref{app:raylift-details}, and additional evaluation protocols and results are provided in Appendix~\ref{app:additional-results}.


\subsection{Base Architecture and Benchmark Configurations}
\label{app:base-architecture}

All configurations use a ResNet-50 image backbone and an FPN neck within the ALOcc framework~\citep{chen2025alocc}, retaining its stereo geometry branch and voxel-level occupancy prediction.
Table~\ref{tab:benchmark-configs} summarizes the dataset-specific camera inputs, depth and voxel grids, temporal settings, and MFL head counts.

\begin{table}[t]

\caption{
\textbf{Benchmark configurations.}
Input resolution is reported as width $\times$ height.
All depth grids use $0.5\,\mathrm{m}$ intervals, and all models use a ResNet-50 image backbone.
}
\label{tab:benchmark-configs}

\begin{center}
\begin{tabular}{lccc}
\toprule
Setting
    & Occ3D-nuScenes
    & SurroundOcc
    & Occ3D-Waymo \\
\midrule
Cameras
    & 6 & 6 & 5 \\
Input resolution
    & $704\times256$
    & $1600\times896$
    & $960\times640$ \\
Depth range (m)
    & $[1,45)$
    & $[1,60)$
    & $[1,58)$ \\
Depth bins
    & 88 & 118 & 114 \\
Voxel extent (m)
    & $[-40,40]^2\times[-1,5.4]$
    & $[-50,50]^2\times[-5,3]$
    & $[-40,40]^2\times[-1,5.4]$ \\
Voxel size (m)
    & $0.4$ & $0.5$ & $0.4$ \\
Voxel dimensions
    & $200\times200\times16$
    & $200\times200\times16$
    & $200\times200\times16$ \\
Temporal voxel fusion
    & 16 frames
    & Disabled
    & 16 frames \\
MFL heads
    & 8 & 8 & 4 \\
Visibility fusion
    & Yes & No & Yes \\
\bottomrule
\end{tabular}
\end{center}

\end{table}


\subsection{Training Objectives}
\label{app:training-details}

RayLift retains the voxel-level occupancy and stereo-depth supervision of the base model~\citep{chen2025alocc}.
We additionally apply frustum-level semantic supervision and, for Occ3D-nuScenes and SurroundOcc, image-level semantic supervision.
Both auxiliary objectives use the occupancy head's mask and dice losses, with class-frequency-aware weighting and uncertainty-based point sampling.

For frustum supervision, we project occupied GT voxel centers into each camera and transform their image coordinates according to the applied image augmentation.
Projected points are assigned to image feature-map cells, and the nearest point in each cell determines the semantic target and corresponding depth bin.
These targets supervise the routed frustum features before voxel aggregation using the losses in Eq.~\ref{eq:frustum-loss}.

The complete training objective is
\begin{equation}
    \mathcal{L}=
    \mathcal{L}_{\mathrm{occ}}+
    \mathcal{L}_{\mathrm{depth}}+
    \lambda_{\mathrm{img}}\mathcal{L}_{\mathrm{img}}+
    \lambda_{\mathrm{frust}}\mathcal{L}_{\mathrm{frust}},
    \label{eq:app-total-loss}
\end{equation}
where $\mathcal{L}_{\mathrm{occ}}$ and $\mathcal{L}_{\mathrm{depth}}$ denote the base occupancy and depth objectives.
For Occ3D-nuScenes and SurroundOcc, we set $\lambda_{\mathrm{img}}=\lambda_{\mathrm{frust}}=0.1$.
For Occ3D-Waymo, we set $\lambda_{\mathrm{img}}=0$ because our Waymo training data does not include the semantic LiDAR annotations required to construct image-level targets.
Frustum supervision remains enabled with $\lambda_{\mathrm{frust}}=0.1$, using targets derived from the semantic occupancy annotations.


\subsection{Optimization and Training Schedule}
\label{app:optimization}

Across all three benchmarks, we optimize RayLift using AdamW with an initial learning rate of $2\times10^{-4}$, weight decay of $0.01$, and a total batch size of $16$ across eight NVIDIA A100 GPUs.
We maintain an exponential moving average (EMA) of the model parameters with decay $0.999$ and use the EMA weights for evaluation.
The main Occ3D-nuScenes model and its ablations are trained for $12$ epochs, while the SurroundOcc and Occ3D-Waymo models are trained for $24$ and $12$ epochs, respectively.

We apply linear learning-rate warmup for the first $200$ iterations, starting at $10^{-3}$ of the initial learning rate, followed by a constant learning rate.
Gradients are clipped to a maximum norm of $5$.
Unless otherwise specified, the Occ3D-nuScenes ablations retain the same optimization, augmentation, geometry supervision, and temporal configuration.


\subsection{Runtime and Hardware}
\label{app:runtime}

Inference speed is measured on a single NVIDIA A100 GPU using the PyTorch FP32 backend.
Under this setting, the main Occ3D-nuScenes configuration achieves $5.2$ FPS.
The added operations comprise feature-head transformations, OT routing, and the CRRC branch, while visibility-conditioned temporal fusion adds one scalar visibility channel per voxel.

\section{Additional Results and Analyses}
\label{app:additional-results}

This appendix provides full benchmark comparisons, detailed protocols for the representation and prediction analyses in Sec.~\ref{sec:ablation}, and additional qualitative results.


\subsection{Occ3D-nuScenes: Camera-Mask Semantic Occupancy}
\label{app:camera-mask-results}

For comparison with methods using camera-visible-mask supervision, we separately train RayLift with the official GT camera-visibility masks.
Table~\ref{tab:results_occ3d_mask} reports $\mathrm{mIoU}^{m}$ over the 17 semantic classes and $\mathrm{mIoU}^{m}_{D}$ over the eight dynamic classes following ALOcc~\citep{chen2025alocc}, both evaluated on camera-visible voxels.
RayLift achieves $46.2\,\mathrm{mIoU}^{m}$ and $39.7\,\mathrm{mIoU}^{m}_{D}$, compared with $45.5$ and $38.9$ for ALOcc, respectively.

\begin{table}[t]

\caption{
\textbf{Semantic occupancy results on Occ3D-nuScenes with camera-visible-mask supervision}.
$\mathrm{mIoU}^{m}$ denotes semantic mIoU evaluated on camera-visible voxels, while $\mathrm{mIoU}^{m}_{D}$ averages the eight dynamic classes following ALOcc~\citep{chen2025alocc}.
All methods use camera-only input and a ResNet-50 backbone.
FPS values are taken from the respective papers unless otherwise stated.
For ALOcc, we report the result obtained from its released checkpoint and configuration.
}
\label{tab:results_occ3d_mask}

\begin{center}
\begin{tabular}{l|cc|cc|c}
\toprule
Method & Backbone & Input Size &
$\mathrm{mIoU}^{m}_{D}$ (\%) $\uparrow$ &
$\mathrm{mIoU}^{m}$ (\%) $\uparrow$ &
FPS \\
\midrule
BEVDetOcc-SF~\citep{huang2021bevdet} & R50 & 704 $\times$ 256 & 34.4 & 41.9 & 6.5 \\
UniOCC~\citep{pan2023uniocc} & R50 & 704 $\times$ 256 & - & 39.7 & - \\
FB-Occ~\citep{li2023fbbev} & R50 & 704 $\times$ 256 & 34.2 & 39.8 & 10.3 \\
SurroundSDF~\citep{liu2024surroundsdf} & R50 & 704 $\times$ 256 & 36.2 & 42.4 & - \\
FlashOCC~\citep{yu2023flashocc} & R50 & 704 $\times$ 256 & 24.7 & 32.0 & 29.6 \\
COTR~\citep{ma2024cotr} & R50 & 704 $\times$ 256 & 38.6 & 44.5 & 0.5 \\
ViewFormer~\citep{li2024viewformer} & R50 & 704 $\times$ 256 & 35.0 & 41.9 & - \\
OPUS~\citep{wang2024opus} & R50 & 704 $\times$ 256 & 33.3 & 36.2 & 8.2 \\
\midrule
ALOcc~\citep{chen2025alocc} & R50 & 704 $\times$ 256 & 38.9 & \underline{45.5} & 6.0 \\
STCOcc~\citep{liao2025stcocc} & R50 & 704 $\times$ 256 & \underline{39.0} & 44.6 & - \\
HBEVOcc~\citep{lyu2026hbevocc} & R50 & 704 $\times$ 256 & 38.3 & 44.0 & 4.5 \\
Dr.Occ~\citep{zhu2026drocc} & R50 & 704 $\times$ 256 & 38.2 & 44.1 & - \\
\midrule
\rowcolor{blue!10} \textbf{RayLift (Ours)} & R50 & 704 $\times$ 256 & \textbf{39.7} & \textbf{46.2} & 5.2 \\
\bottomrule
\end{tabular}
\end{center}

\end{table}


\subsection{SurroundOcc}
\label{app:surroundocc}

Table~\ref{tab:results_surroundocc} provides the full comparison on SurroundOcc~\citep{wei2023surroundocc}, reporting occupied IoU, semantic mIoU, $\mathrm{mIoU}_{D}$, and per-class IoU for camera-only methods.
Our configuration uses eight MFL heads and disables temporal voxel fusion.
The remaining architecture and training settings are provided in Appendix~\ref{app:implementation}.

\NewDocumentCommand{\csq}{om}{%
\IfNoValueTF{#1}{%
    \textcolor{#2}{\rule{1.2ex}{1.2ex}}%
}{%
    \textcolor[#1]{#2}{\rule{1.2ex}{1.2ex}}%
}%
}

\newcolumntype{g}{>{\columncolor[gray]{0.85}}c}

\begin{table}[t]

\caption{
\textbf{Semantic occupancy results on SurroundOcc}~\citep{wei2023surroundocc}.
IoU denotes occupied-voxel IoU, while mIoU denotes the mean IoU over the 16 semantic classes.
$\mathrm{mIoU}_{D}$ averages the eight dynamic classes: bicycle, bus, car, construction vehicle, motorcycle, pedestrian, trailer, and truck.
}
\label{tab:results_surroundocc}

\begin{center}
\resizebox{\textwidth}{!}{
\begin{tabular}{l|c|ggg|ccccc ccccc ccccc c}
\toprule
Method &
\rotatebox{90}{Backbone} &
\rotatebox{90}{IoU(\%)} &
\rotatebox{90}{mIoU(\%)} &
\rotatebox{90}{$\mathrm{mIoU}_{D}(\%)$} &
\rotatebox{90}{\csq[rgb]{0.44,0.50,0.56} barrier} &
\rotatebox{90}{\csq[rgb]{0.86,0.08,0.24} bicycle} &
\rotatebox{90}{\csq[rgb]{1.00,0.50,0.31} bus} &
\rotatebox{90}{\csq[rgb]{1.00,0.62,0.00} car} &
\rotatebox{90}{\csq[rgb]{0.91,0.59,0.27} cons. veh.} &
\rotatebox{90}{\csq[rgb]{1.00,0.24,0.39} motorcycle} &
\rotatebox{90}{\csq[rgb]{0.00,0.00,0.90} pedestrian} &
\rotatebox{90}{\csq[rgb]{0.18,0.31,0.31} traffic cone} &
\rotatebox{90}{\csq[rgb]{1.00,0.55,0.00} trailer} &
\rotatebox{90}{\csq[rgb]{1.00,0.39,0.28} truck} &
\rotatebox{90}{\csq[rgb]{0.00,0.81,0.75} driv. surf.} &
\rotatebox{90}{\csq[rgb]{0.69,0.00,0.29} other flat} &
\rotatebox{90}{\csq[rgb]{0.29,0.00,0.29} sidewalk} &
\rotatebox{90}{\csq[rgb]{0.44,0.71,0.24} terrain} &
\rotatebox{90}{\csq[rgb]{0.87,0.72,0.53} manmade} &
\rotatebox{90}{\csq[rgb]{0.00,0.69,0.00} vegetation} \\
\midrule

BEVFormer~\citep{li2022bevformer} & R101 & 30.5 & 16.8 & 14.2 &
14.2 & 6.6 & 23.5 & 28.3 & 8.7 & 10.8 & 6.6 & 4.1 &
11.2 & 17.8 & 37.3 & 18.0 & 22.9 & 22.2 & 13.8 & 22.2 \\

TPVFormer~\citep{huang2023tpvformer} & R101 & 30.9 & 17.1 & 14.0 &
16.0 & 5.3 & 23.9 & 27.3 & 9.8 & 8.7 & 7.1 & 5.2 &
11.0 & 19.2 & 38.9 & 21.3 & 24.3 & 23.2 & 11.7 & 20.8 \\

SurroundOcc~\citep{wei2023surroundocc} & R101 & 31.5 & 20.3 & 18.4 &
20.6 & 11.7 & 28.1 & 30.9 & 10.7 & 15.1 &
14.1 & 12.1 &
\underline{14.4} & 22.3 & 37.3 & 23.7 & 24.5 & 22.8 & 14.9 & 21.9 \\

GaussianFormer~\citep{huang2024gaussianformer} & R101 & 29.8 & 17.3 & 17.3 &
19.5 & 11.3 & 26.1 & 29.8 & 10.5 & 13.8 & 12.6 & 8.7 &
12.7 & 21.6 & 39.6 & 23.3 & 24.5 & 23.0 & 9.6 & 19.1 \\

GaussianFormer2~\citep{huang2025gaussianformer2} & R101 & 31.7 & 20.8 & 18.7 &
\underline{21.4} & 13.4 & \textbf{28.5} & 30.8 & 10.9 & 15.8 & 13.6 & 10.5 &
14.0 & 22.9 & 40.6 & 24.4 & 26.1 & 24.3 & 13.8 & 22.0 \\

\midrule

BEVDetOcc~\citep{huang2021bevdet} & R50 & 29.2 & 17.5 & 14.1 &
18.1 & 2.1 & 25.5 & 29.5 & 11.6 & 9.5 & 7.0 & 4.4 &
7.3 & 20.1 & 40.4 & 21.3 & 26.3 & 23.8 & 11.5 & 21.6 \\

ALOcc~\citep{chen2025alocc} & R50 &
\underline{34.7} & \underline{24.0} & \underline{21.7} &
\textbf{23.8} & \underline{17.4} & 28.0 &
\underline{32.9} & \underline{17.0} & \underline{20.2} &
\underline{17.2} & \textbf{16.9} &
\textbf{15.4} & \textbf{25.5} &
\underline{41.8} & \underline{26.7} & \underline{28.3} &
\underline{27.0} & \underline{18.6} & \underline{27.0} \\

\midrule

\textbf{RayLift (Ours)} & R50 &
\textbf{35.5} & \textbf{24.3} & \textbf{22.0} &
\textbf{23.8} & \textbf{17.9} & \underline{28.3} &
\textbf{33.1} & \textbf{17.4} & \textbf{21.1} &
\textbf{17.3} & \underline{16.5} &
\textbf{15.4} & \underline{25.4} &
\textbf{42.7} & \textbf{26.9} & \textbf{29.1} &
\textbf{27.6} & \textbf{19.1} & \textbf{27.6} \\

\bottomrule
\end{tabular}
}
\end{center}

\end{table}


\subsection{Occ3D-Waymo}
\label{app:waymo}

\paragraph{Comparison protocol.}
We follow ALOcc's Occ3D-Waymo training and evaluation settings~\citep{chen2025alocc}.
Both methods use five camera views, a ResNet-50 backbone, $960\times640$ input resolution (width$\times$height), and a 16-frame temporal configuration.
Both methods are trained for $12$ epochs with a total batch size of $16$.
Evaluation uses the same validation split and voxel grid, with predictions evaluated within the intersection of the official camera-visibility and field-of-view masks.
Semantic $\mathrm{mIoU}$ is averaged over the same 14 classes, excluding motorcycle.
Our configuration uses four MFL heads and visibility-conditioned temporal fusion; the remaining implementation details are provided in Appendix~\ref{app:implementation}.

\begin{table}[t]

\caption{
\textbf{Semantic occupancy results on Occ3D-Waymo.}
Following CVT-Occ~\citep{ye2024cvtocc} and ALOcc~\citep{chen2025alocc}, mIoU is computed over the 14 reported semantic classes, excluding motorcycle.
RayLift uses camera-only input, a ResNet-50 backbone, and $960\times640$ input resolution (width $\times$ height).
}
\label{tab:results_waymo3d}

\begin{center}
\resizebox{\textwidth}{!}{
\begin{tabular}{l|c|cccccccccccccc}
\toprule
Method &
\rotatebox{90}{mIoU(\%)} &
\rotatebox{90}{Gen. Obj.} &
\rotatebox{90}{Vehicle} &
\rotatebox{90}{Pedestrian} &
\rotatebox{90}{Sign} &
\rotatebox{90}{Cyclist} &
\rotatebox{90}{T. Light} &
\rotatebox{90}{Pole} &
\rotatebox{90}{Cons. Cone} &
\rotatebox{90}{Bicycle} &
\rotatebox{90}{Building} &
\rotatebox{90}{Vegetation} &
\rotatebox{90}{Tree Trunk} &
\rotatebox{90}{Road} &
\rotatebox{90}{Walkable} \\
\midrule
BEVFormer-w/o TSA~\citep{li2022bevformer} &
23.87 & \underline{7.50} & 34.54 & 21.07 & 9.69 &
\underline{20.96} & 11.48 & 11.48 &
14.06 & 14.51 & 23.14 & 21.82 & 8.57 & 78.45 & 56.89 \\

BEVFormer~\citep{li2022bevformer} &
24.58 & 7.18 & 36.06 & 21.00 & 9.76 & 20.23 & 12.61 & 14.52 &
14.70 & 16.06 & 23.98 & 22.50 & 9.39 & 79.11 & 57.04 \\

SOLOFusion~\citep{park2023solofusion} &
24.73 & 4.97 & 32.45 & 18.28 & 10.33 & 17.14 & 8.07 & 17.83 &
16.23 & 19.30 & 31.49 & 28.98 & 16.93 & 70.95 & 53.28 \\

BEVFormer-WrapConcat~\citep{li2022bevformer} &
25.07 & 6.20 & 36.17 & 20.95 & 9.56 & 20.58 & 12.82 & 16.24 &
14.31 & 16.78 & 25.14 & 23.56 & 12.81 & 79.04 & 56.83 \\

CVT-Occ~\citep{ye2024cvtocc} &
27.37 & 7.44 & \underline{41.00} & 23.93 & 11.92 & 20.81 & 12.07 & 18.03 &
16.88 & \underline{21.37} & 29.40 & 27.42 & 14.67 &
\underline{79.12} & 59.09 \\

ALOcc~\citep{chen2025alocc} &
\underline{30.03} & 6.51 & 39.61 &
\underline{24.14} & \underline{20.84} & 20.56 &
\underline{20.56} & \underline{24.28} &
\underline{17.95} & 12.22 &
\underline{35.67} & \underline{37.25} &
\underline{22.45} & 78.42 & \underline{59.91} \\

\midrule
\textbf{RayLift (Ours)} &
\textbf{36.58} &
\textbf{11.16} & \textbf{47.11} & \textbf{29.82} & \textbf{24.88} &
\textbf{25.03} & \textbf{22.01} & \textbf{28.19} & \textbf{28.20} &
\textbf{24.34} & \textbf{44.76} & \textbf{44.69} & \textbf{26.94} &
\textbf{84.35} & \textbf{70.62} \\
\bottomrule
\end{tabular}
}
\end{center}

\end{table}


\subsection{Per-Ray Representation Analysis}
\label{app:rank-analysis}

This subsection specifies the routing controls and measurement protocols underlying Table~\ref{tab:routing_analysis} and the semantic-feature analysis in Sec.~\ref{sec:ablation}.

\paragraph{Routing controls.}
All three variants use eight feature heads and the same affinity-network architecture, supervision, and remaining modules.
Each variant is trained with its respective routing rule and evaluated using its epoch-12 EMA checkpoint.
Let $Z_{g,d}=A_{g,d}/\tau$ denote the scaled head--depth affinities and $\nu_d$ the normalized predicted lifting mass, omitting image-location subscripts.
Independent softmax computes
\begin{equation}
    p^{\mathrm{ind}}(g\mid d)=
    \frac{\exp Z_{g,d}}
         {\sum_{g'}\exp Z_{g',d}}.
    \label{eq:routing-independent-softmax}
\end{equation}
Shared softmax first averages the affinities over depth using the lifting masses, then applies a single head mixture at every depth:
\begin{equation}
\begin{aligned}
    \overline{Z}_g
    &= \sum_d \nu_d Z_{g,d}, \\
    p^{\mathrm{shared}}(g\mid d)
    &=
    \frac{\exp \overline{Z}_g}
         {\sum_{g'}\exp \overline{Z}_{g'}}.
\end{aligned}
\label{eq:routing-shared-softmax}
\end{equation}
The OT variant retains the five-step log-domain Sinkhorn solver used in the main model.

\paragraph{Ray selection for routing analysis.}
We randomly select one frame from each of the 150 validation scenes using seed $0$ and evaluate all six cameras.
At each feature-cell depth bin, we assign the majority semantic label among the projected occupied GT voxels.
We retain rays containing at least two occupied bins with different GT classes separated by at least $1\,\mathrm{m}$.
Selection depends only on GT labels and imposes neither a camera-visibility condition nor an intervening-free-space requirement.
The same $138{,}323$ rays yield valid measurements for all three models.

\paragraph{Effective rank and singular-value ratio.}
For each selected ray, we analyze the actual lifted $D\times C$ feature matrix before voxel aggregation, including all depth bins.
GT labels determine ray selection but do not mask the feature matrix.
We use the predicted lifting masses and returned routing weights without additional normalization of the routing weights.

Let $s_1\geq s_2\geq\cdots$ denote the singular values.
Values at or below $10^{-6}s_1$ are treated as zero, and effective rank is computed as
\begin{equation}
    r_{\mathrm{eff}}
    =
    \exp\left(-\sum_i w_i\log w_i\right),
    \qquad
    w_i=\frac{s_i}{\sum_j s_j},
    \label{eq:app-effective-rank}
\end{equation}
with $0\log0=0$.
We also compute $s_2/s_1$.
Both statistics are calculated separately for each ray and then averaged over the common ray set.
These feature measurements use the 150-frame subset; the RayIoU scores in Table~\ref{tab:routing_analysis} use the full validation set.

\paragraph{Semantic similarity across depth.}
In a separate analysis of RayLift, we randomly select one frame per validation scene using seed $0$ and evaluate all six cameras.
GT labels are assigned to feature-cell depth bins by the same majority-label procedure described above.
We consider all pairs of occupied bins along a feature ray separated by at least $1\,\mathrm{m}$, including same-class pairs from single-class rays.
We impose neither a camera-visibility condition nor an intervening-free-space requirement.
Cosine similarity is computed between lifted features before voxel aggregation.
Pairs containing nonfinite vectors or vectors with norm at or below $10^{-8}$ are excluded.

\paragraph{Matching semantic-pair distributions.}
We group pairs into strata defined by the farther GT class and $1\,\mathrm{m}$ bins of the nearer and farther depths.
Only strata containing both same-class and different-class pairs are retained.
Within each stratum, we compute each group's mean cosine similarity using all valid pairs.
We then aggregate both groups using identical weights, with each stratum weighted by the smaller of its two group counts.
This matches the groups' class and depth distributions without requiring one-to-one pairing.
The common strata cover $99.9\%$ of valid same-class pairs and $94.5\%$ of valid different-class pairs.

\begin{figure}[t]
    \centering
    \includegraphics[width=0.9\textwidth]{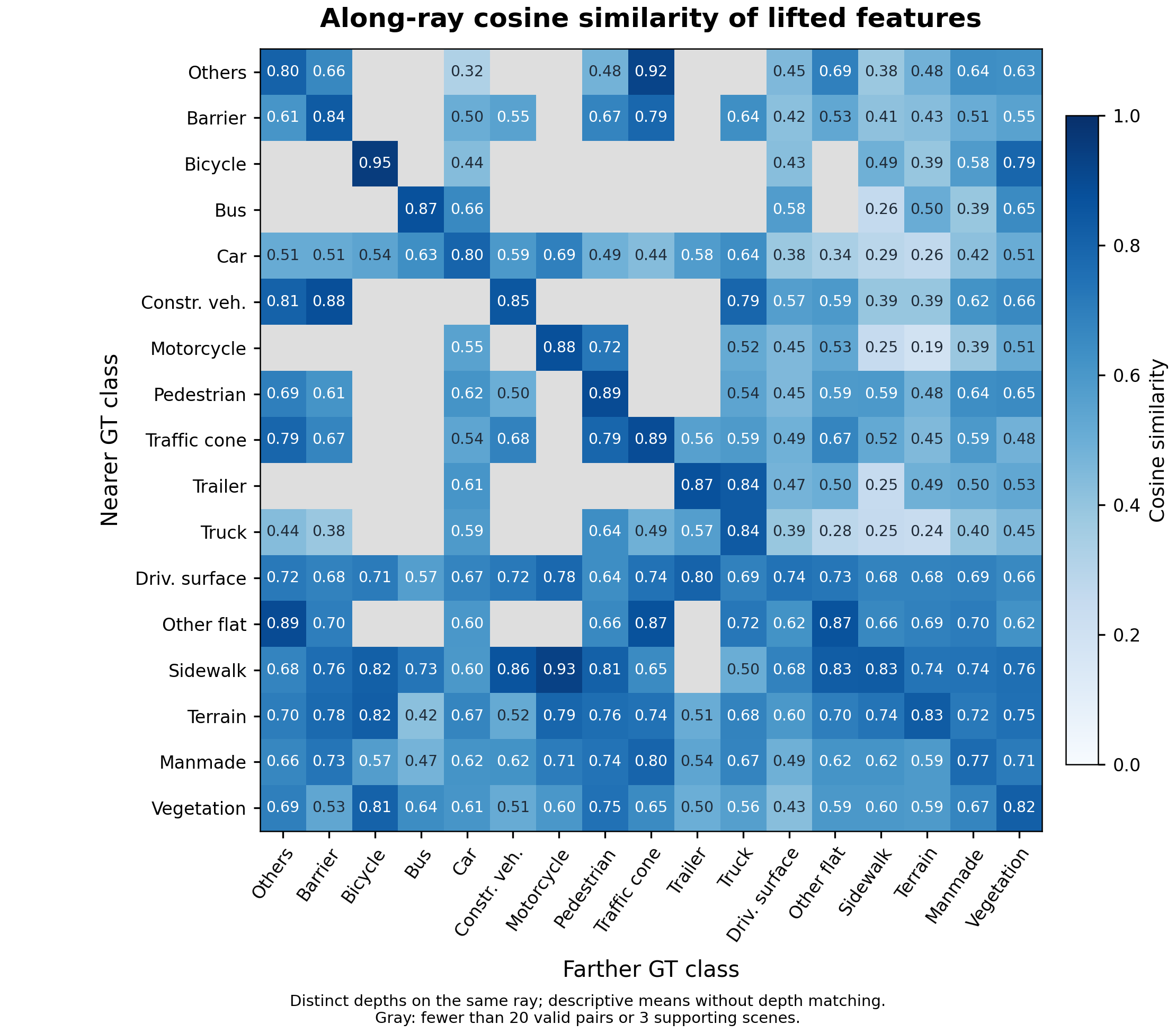}
    \caption{
    \textbf{Class-pair cosine similarity of lifted features before voxel pooling.}
    Rows and columns denote the nearer and farther GT semantic classes,
    respectively.
    Each entry averages cosine similarity over occupied depth pairs along
    the same feature ray with at least $1\,\mathrm{m}$ depth separation.
    Diagonal entries compare distinct depths of the same semantic class.
    Evaluation uses one frame from each of the 150 validation scenes.
    Gray cells contain fewer than 20 valid pairs or fewer than three
    supporting scenes.
    These descriptive class-pair means are not depth-matched; the matched
    aggregate comparison is reported in the accompanying text.
    }
    \label{fig:app-lift-cosine}
\end{figure}

\paragraph{Class-pair cosine similarity.}
Figure~\ref{fig:app-lift-cosine} breaks down feature similarity by the nearer and farther GT classes using the same frames and eligible pairs as the semantic-similarity analysis.
Each cell reports mean cosine similarity.
Diagonal entries correspond to same-class pairs at distinct depths; off-diagonal entries correspond to different-class pairs.
We display cells containing at least 20 valid pairs from at least three scenes.
These class-pair means are descriptive and are not depth-matched; the aggregate comparison in the main text uses the matching procedure above.

\subsection{Semantic Probes on Frozen Lifted Features}
\label{app:lift-probes}

We evaluate whether the feature variation across depths carries useful semantic information by training pointwise probes on frozen lifted features from ALOcc and RayLift.
The probes classify individual features before voxel aggregation and 3D contextual processing.
Evaluation uses all $6{,}019$ validation samples across 150 scenes, with identical GT-selected pairs for both models.
Results are reported in Table~\ref{tab:lift_probes}.

\paragraph{Pair selection.}
From the projected frustum annotations, we assign the majority occupied GT class to each feature-map cell and depth bin, excluding empty and ignored labels.
For each eligible ray, we select its nearest occupied bin and uniformly sample an occupied bin at least $1\,\mathrm{m}$ farther away.
Pairs are divided into same-class and different-class groups according to whether their GT labels agree.
We retain at most 512 randomly selected pairs per training frame and all eligible rays during validation, using deterministic GT-based sampling shared across models.
This protocol does not require a free-space gap or impose camera-visibility conditions.

\paragraph{Feature extraction.}
We extract the mass-weighted lifted features before voxel aggregation and retain zero-mass vectors.
Each probe receives only one feature vector, without depth, coordinates, visibility, the paired target's feature, or neighboring features.
A single RMS scale computed from each model's training features is applied to its training and validation features, preserving relative feature magnitudes and per-ray rank.
The occupancy models remain frozen throughout probe training.

\paragraph{Probe training.}
We train separate probes for each model using identical architectures and optimization settings.
The linear probe maps the feature vector to 17 occupied semantic classes.
The two-layer MLP uses a hidden dimension of 128 and a ReLU activation; both probe types include biases.
We train on the training split for 20 epochs using AdamW with learning rate $10^{-3}$, weight decay $10^{-4}$, a batch size of 4,096 pairs, and seed 0.
Both targets contribute equally to unweighted cross entropy.
We evaluate the probes after the final training epoch.

\paragraph{Metrics.}
Farther-target accuracy measures whether the predicted class at the farther GT location is correct.
We also report the fraction of pairs with both targets correctly classified.
On different-class pairs, foreground-class confusion measures whether the farther prediction equals the nearer target's GT class, regardless of whether the nearer prediction is correct.

\paragraph{Matched controls.}
We group pairs by the farther GT class and $5\,\mathrm{m}$ bins of the nearer and farther camera-axis depths, retaining strata containing both pair types.
Within each stratum, each group receives total weight $\min(n_{\mathrm{same}},n_{\mathrm{diff}})$, distributed uniformly among its pairs, where $n_{\mathrm{same}}$ and $n_{\mathrm{diff}}$ are the corresponding pair counts.
Aggregating with these weights gives both groups the same farther-class and depth distribution on their common support.

\paragraph{Scope.}
The probes assess semantic information accessible from individual lifted features before subsequent 3D contextual processing.
These features still contain image and stereo context from the frozen feature extractor.
The comparison evaluates the learned representations and does not isolate rank from other differences between the pretrained models.


\subsection{Qualitative Results}
\label{app:qualitative}

\begin{figure}[t]

\begin{center}
\includegraphics[width=0.8\linewidth]{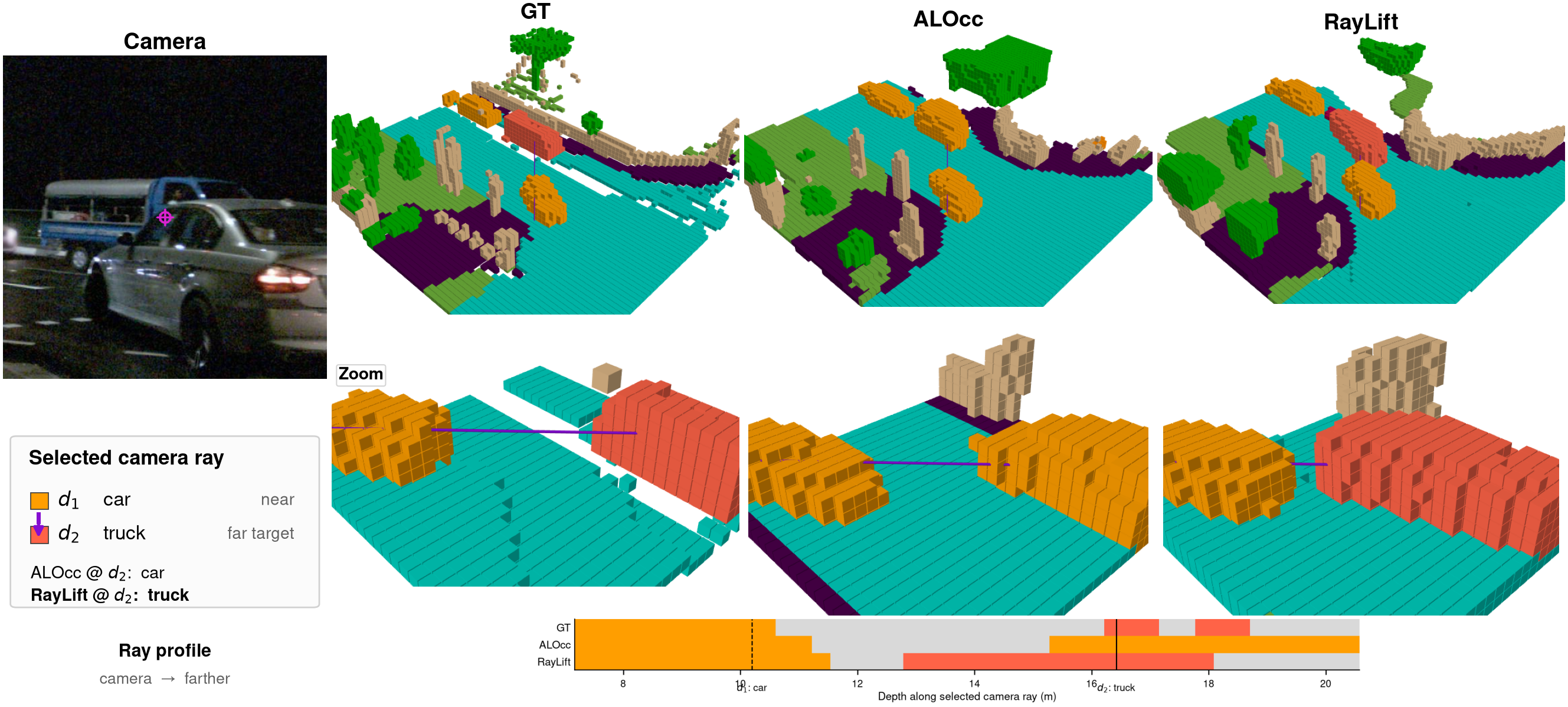}
\vspace{0.8em}
\includegraphics[width=0.8\linewidth]{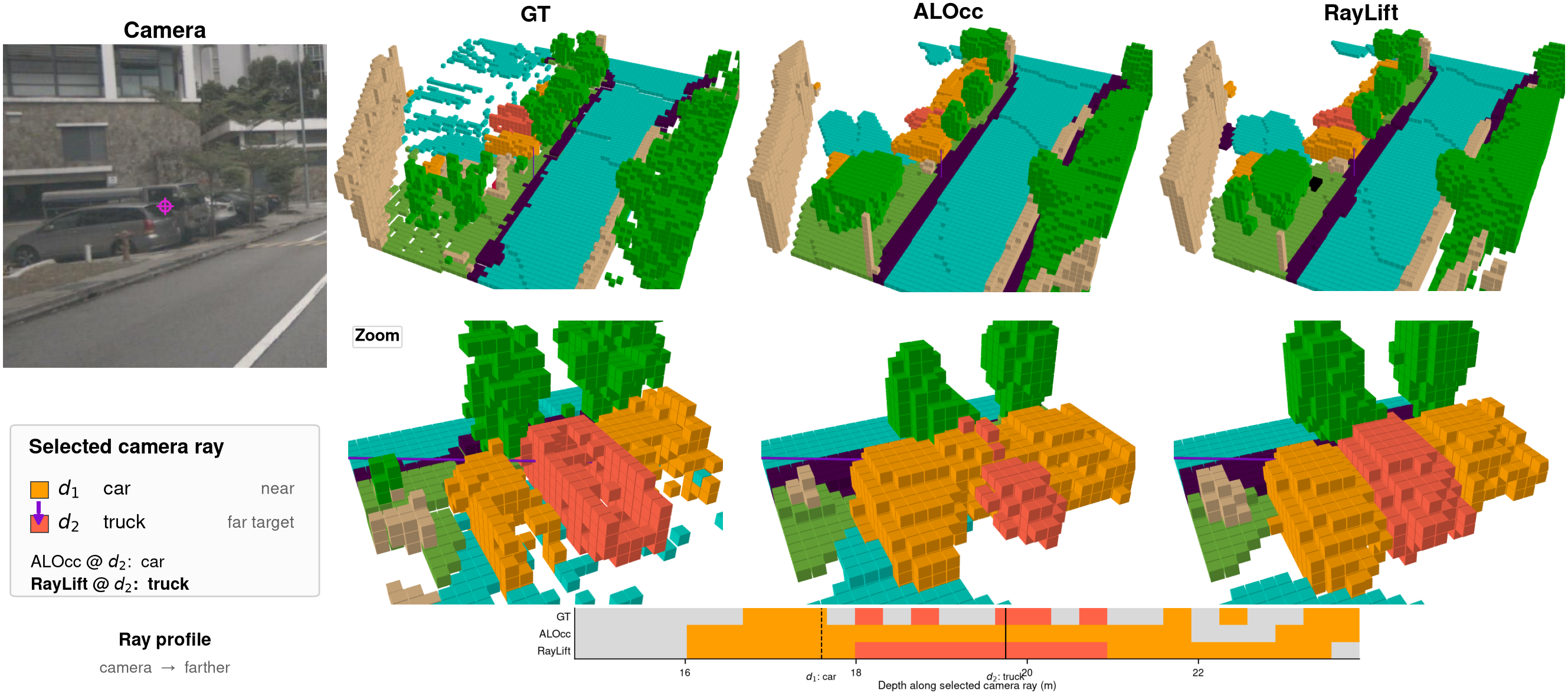}
\vspace{0.8em}
\includegraphics[width=0.8\linewidth]{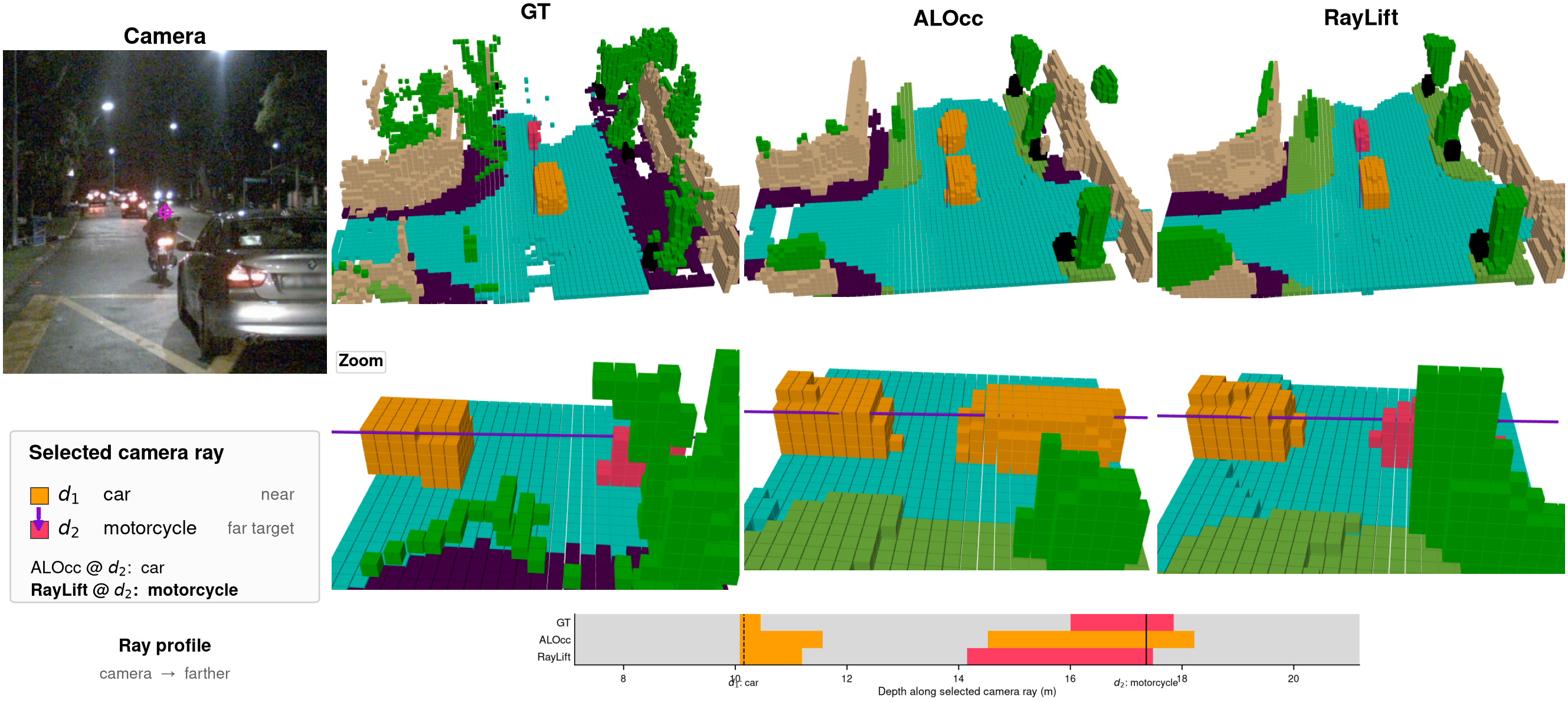}
\end{center}

\caption{
\textbf{Additional qualitative comparisons on Occ3D-nuScenes.}
Each row shows one selected multi-surface ray example.
From left to right, we show the input camera image with the selected ray, ground-truth occupancy, ALOcc prediction, and RayLift prediction.
The zoomed views and ray profiles highlight the semantic labels along the selected ray.
Across these examples, ALOcc tends to repeat the nearer semantics at farther depths, whereas RayLift better recovers the farther semantic target.
}
\label{fig:app_occ3d_nuscenes}

\end{figure}

\textbf{Occ3D-nuScenes.}
Figure~\ref{fig:app_occ3d_nuscenes} extends Fig.~\ref{fig:qualitative} with two car--truck examples and one car--motorcycle example.
In the car--truck cases, ALOcc assigns the nearer car's class to farther truck locations along the selected rays, including a case where other portions of the truck are correctly recognized.
The motorcycle example illustrates voxelization-induced overlap: the motorcycle is visible in the image but obscured by the nearer car in the occupancy rendering.
RayLift predicts the farther target's class correctly along the selected rays in all three examples.

\begin{figure}[t]

\begin{center}
\includegraphics[width=0.8\linewidth]{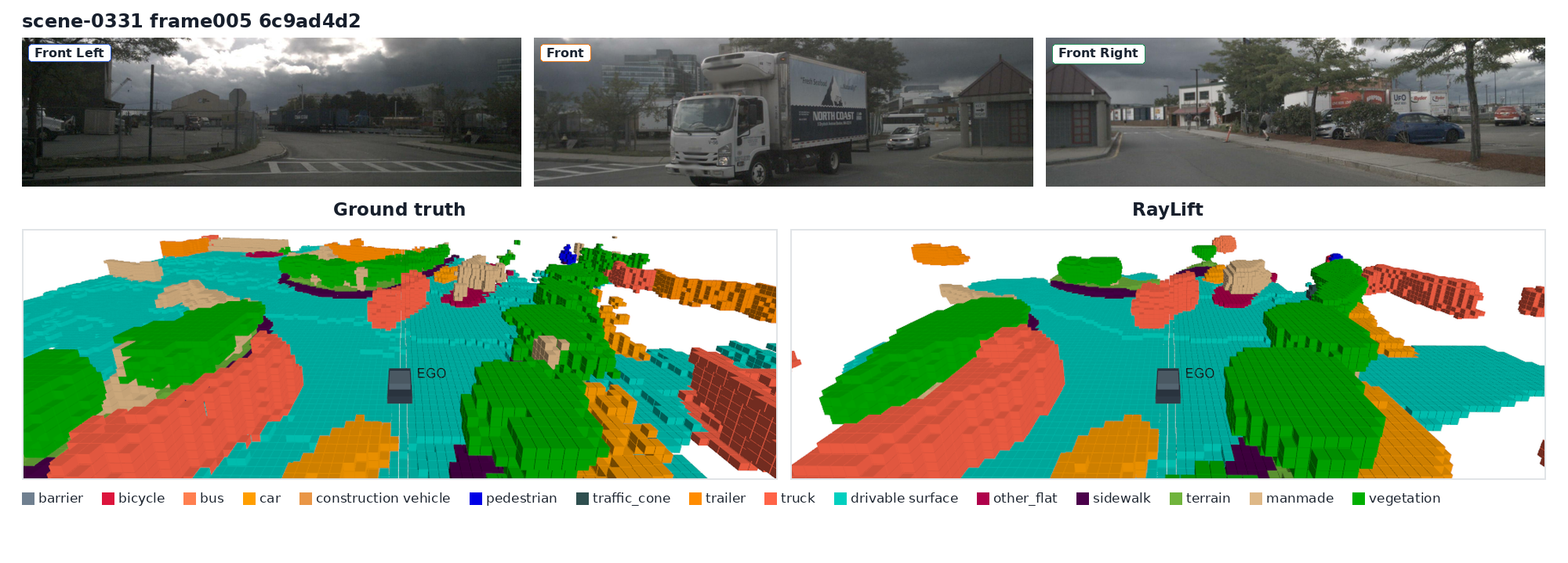}
\includegraphics[width=0.8\linewidth]{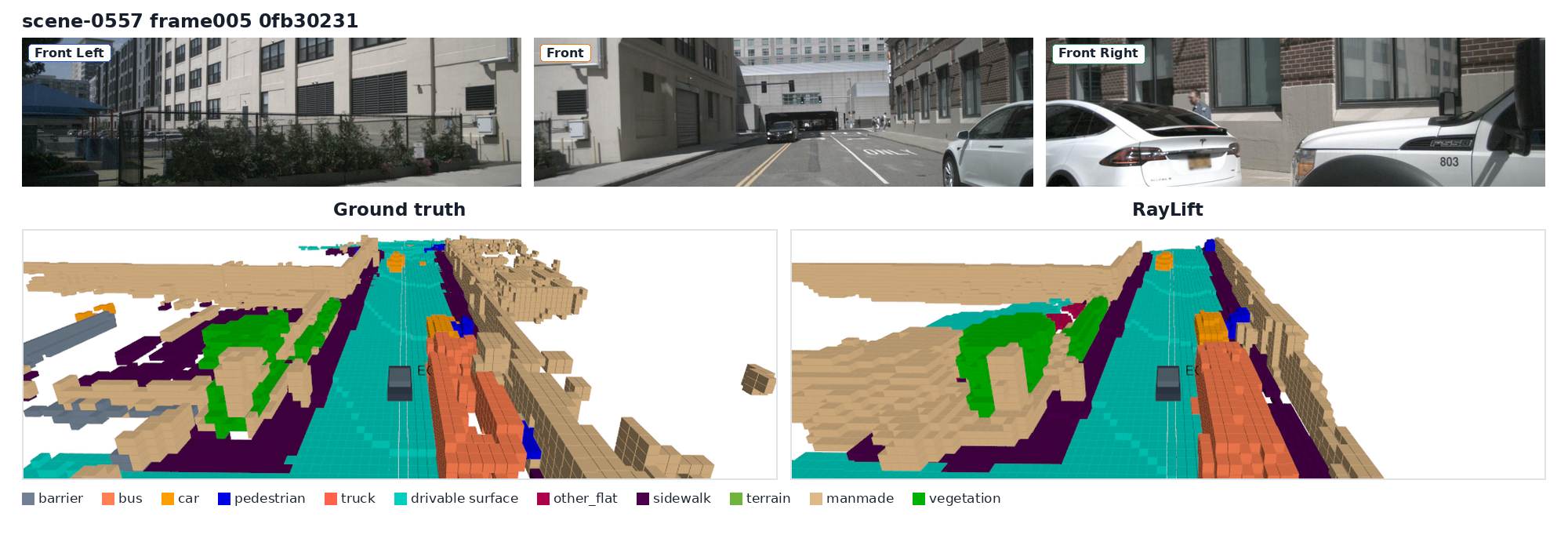}
\includegraphics[width=0.8\linewidth]{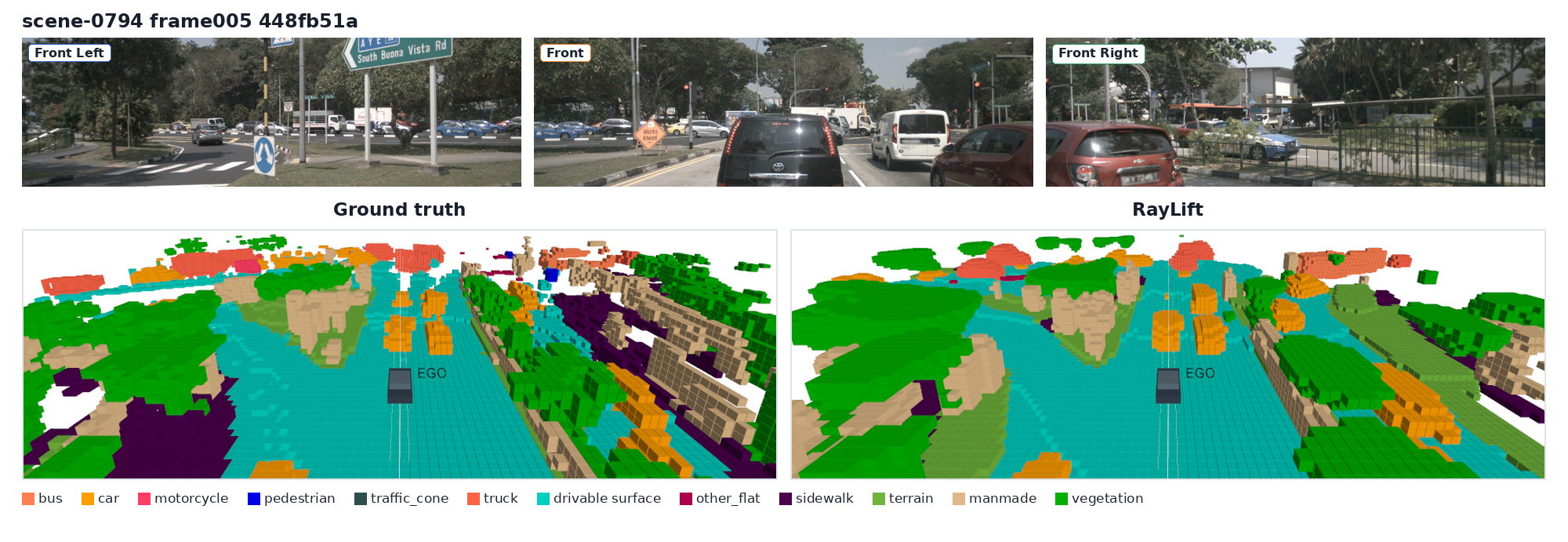}
\includegraphics[width=0.8\linewidth]{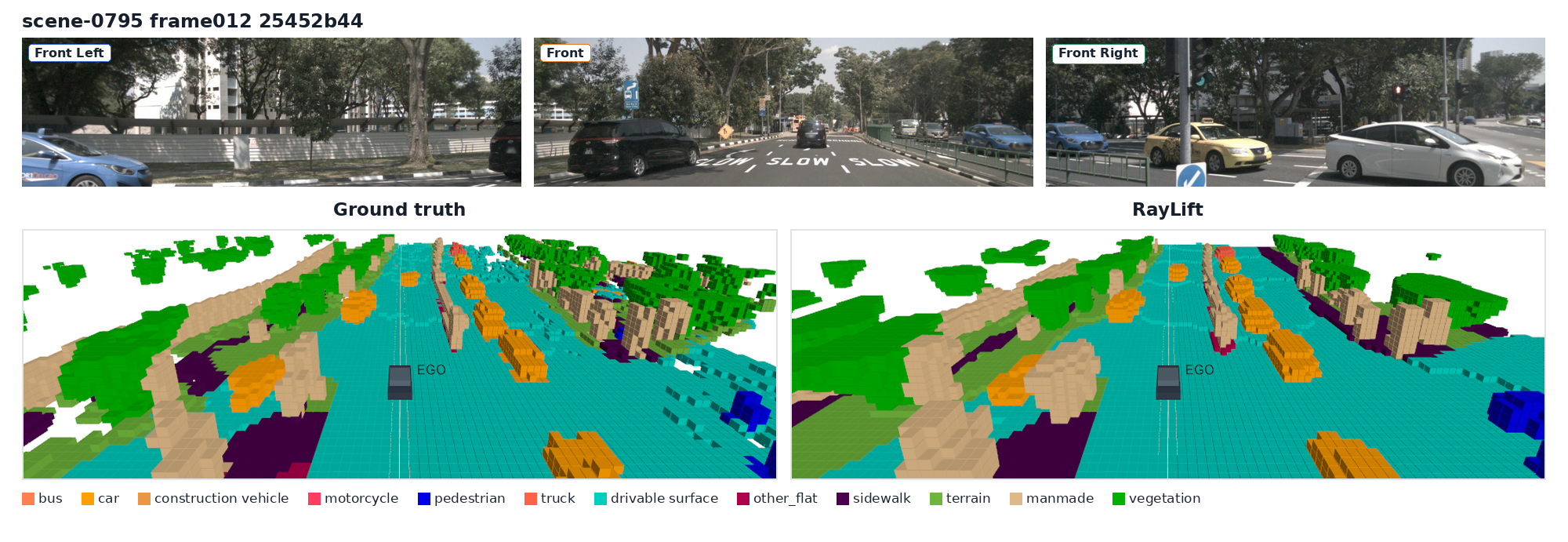}
\end{center}

\caption{
\textbf{Qualitative results on SurroundOcc.}
Each example shows the front-left, front, and front-right camera images alongside ground-truth and RayLift semantic occupancy.
Both voxel renderings use the same front-aligned elevated ego viewpoint, camera framing, and class color palette.
The rendered ego vehicle is a schematic marker at the LiDAR origin; the elevated view facilitates visual comparison with the RGB images rather than exact pixel alignment.
}
\label{fig:app_surroundocc}

\end{figure}

\textbf{SurroundOcc.}
Figure~\ref{fig:app_surroundocc} presents four scenes with front-facing RGB images and paired GT and RayLift occupancy renderings.
Both occupancy panels use the same elevated ego viewpoint aligned with the vehicle's forward direction; they are not pixel-aligned with the RGB image.
Remaining discrepancies include distant and fragmented regions.

\begin{figure}[t]

\begin{center}
\includegraphics[width=0.8\linewidth]{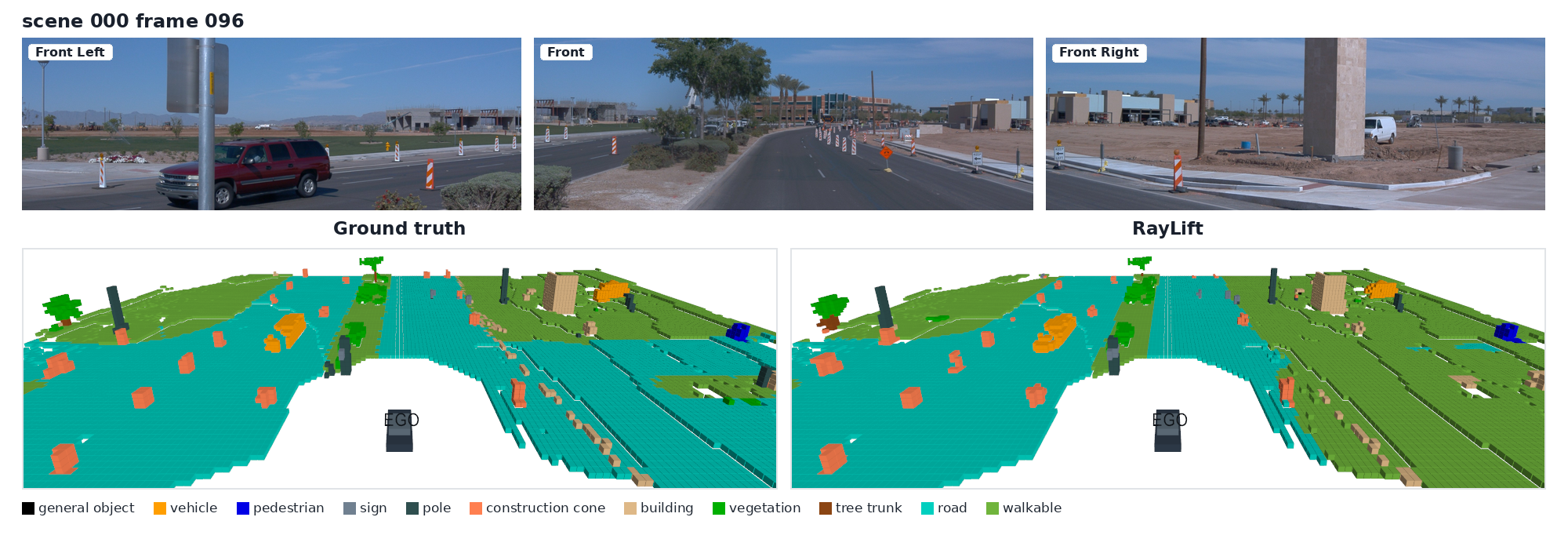}
\includegraphics[width=0.8\linewidth]{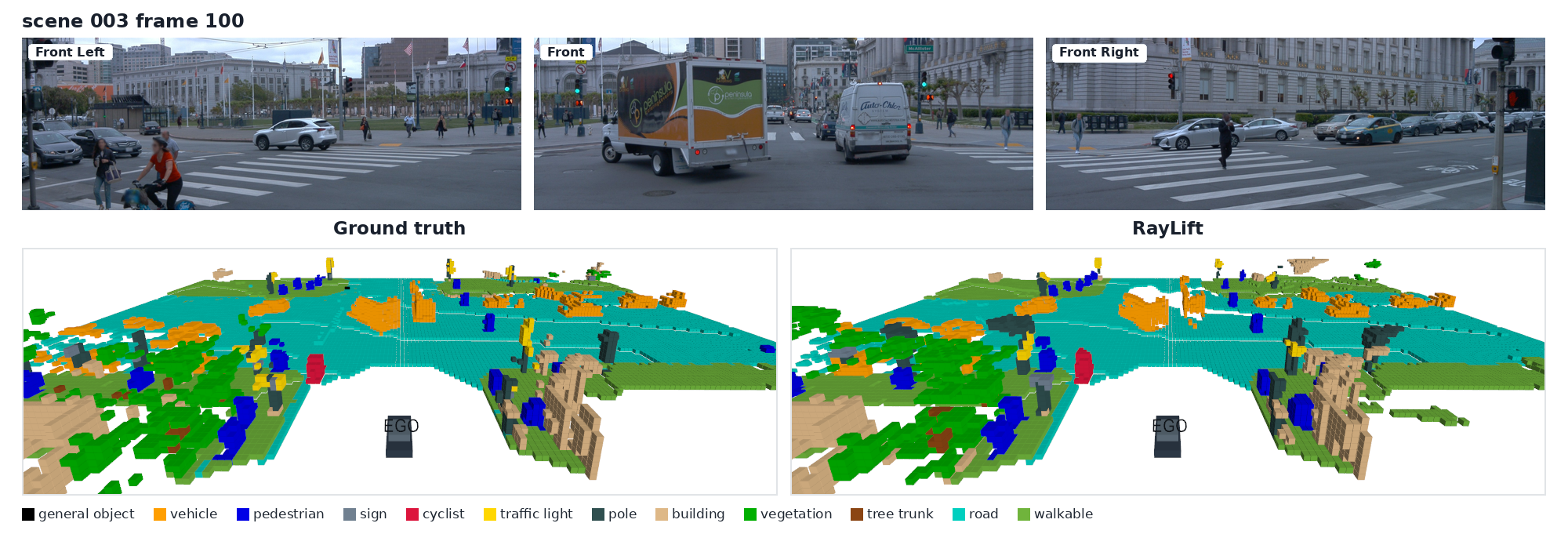}
\includegraphics[width=0.8\linewidth]{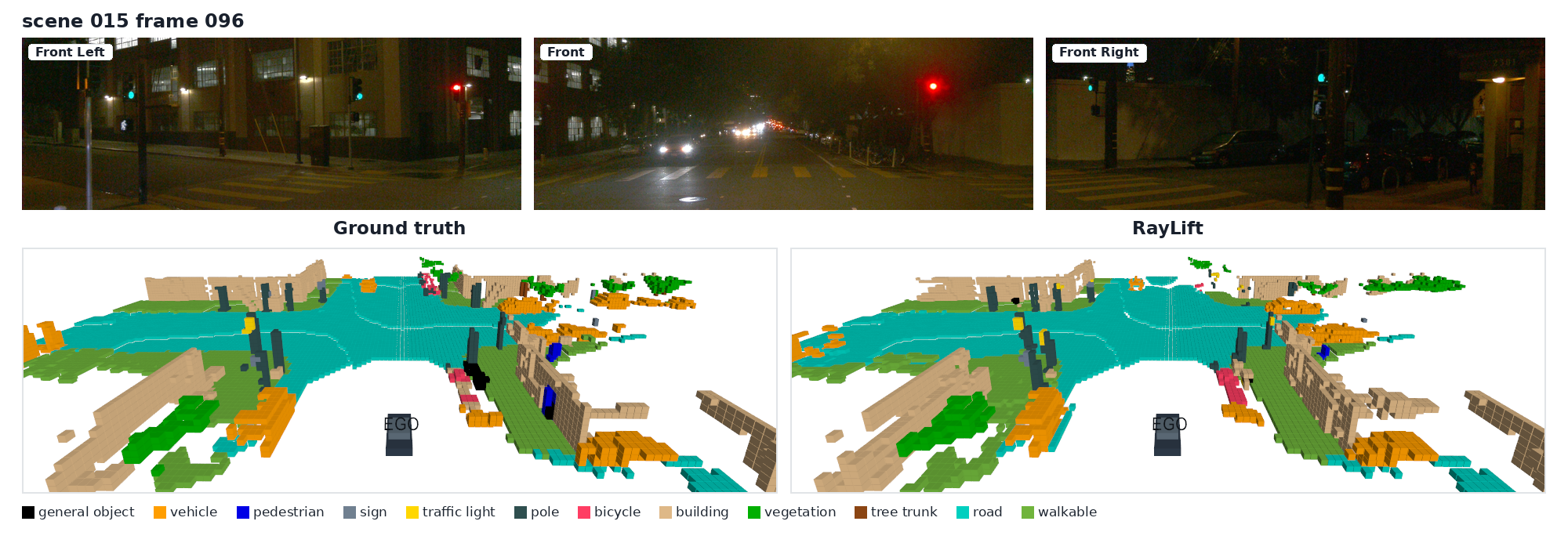}
\includegraphics[width=0.8\linewidth]{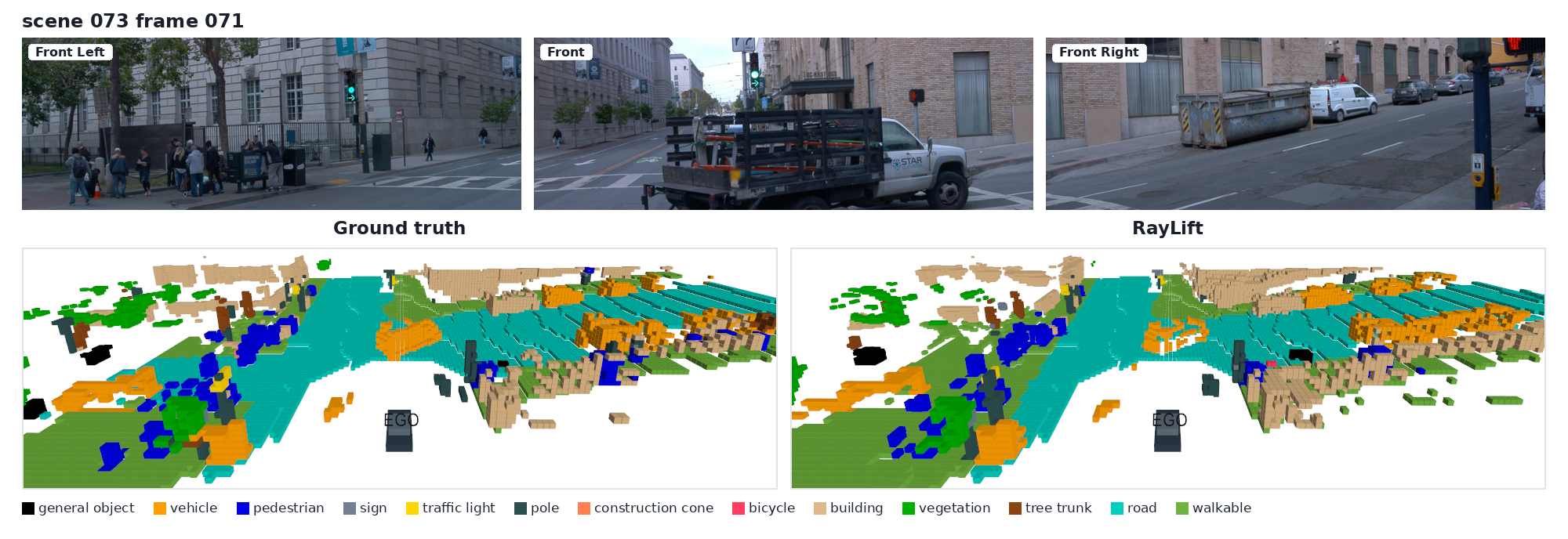}
\end{center}

\caption{
\textbf{Qualitative results on Occ3D-Waymo.}
The front-left, front, and front-right RGB images (top) provide scene context.
Ground-truth (bottom left) and RayLift-predicted (bottom right) semantic occupancy are rendered with the same front-aligned elevated ego viewpoint and semantic color palette.
Both occupancy panels are restricted to the same official camera-visible region for visual comparison.
The ego vehicle is a schematic orientation marker; the elevated rendering is not an exact reprojection of the RGB images.
}
\label{fig:app_occ3d_waymo}

\end{figure}

\textbf{Occ3D-Waymo.}
Figure~\ref{fig:app_occ3d_waymo} shows roadwork scenes, urban intersections, and nighttime driving.
GT and predictions are restricted to the same intersection of the camera-visibility and field-of-view masks and rendered from an identical elevated ego viewpoint.



\end{document}